\documentclass[graybox]{svmult}

\usepackage{type1cm}        
\usepackage{makeidx}         
\usepackage{graphicx}        
\usepackage{multicol}        
\usepackage[bottom]{footmisc}
\usepackage{newtxtext}       
\usepackage[varvw]{newtxmath}       

\usepackage{mathtools}
\usepackage[caption=false]{subfig} 
\usepackage{array}
\usepackage{tikz}
\usetikzlibrary{arrows.meta}
\usepackage[ruled,vlined]{algorithm2e}
\usepackage{booktabs}
\usepackage{cite}
\usepackage[most]{tcolorbox}
\usepackage{empheq}

\usepackage{longtable}
\usepackage{booktabs}
\usepackage{pdflscape}

\graphicspath{{./}}

\usepackage[hidelinks]{hyperref}
\usepackage{orcidlink}
\providecommand{\orcidID}[1]{\orcidlink{#1}}

\newtcolorbox{myoptbox}{
    colback=white, 
    colframe=black, 
    sharp corners, 
    boxrule=0.5pt, 
    enhanced, 
    boxsep=1pt,  
    left=2pt,    
    right=2pt,   
    top=1pt,     
    bottom=1pt   
}

\makeindex

\begin{document}

\title*{A Mixed-Integer Optimization Approach for Finite 2D Tiling Problems%
  \texorpdfstring{\textsuperscript{*}}{}}
\titlerunning{A Mixed-Integer Optimization Approach for Finite 2D Tiling Problems}
\author{Yossi Daniel\orcidID{0009-0007-5029-1896} \and Hillel Kugler\orcidID{0000-0001-7924-5665}}
\institute{Yossi Daniel and Hillel Kugler \at Faculty of Engineering, Bar-Ilan University, Ramat Gan, Israel, \email{danielyd@biu.ac.il, hillelk@biu.ac.il}}

\maketitle

\abstract{Two-dimensional (2D) polygonal tiling presents challenging optimization tasks due to the combinatorial explosion of valid arrangements. We introduce a mixed-integer second-order cone programming (MI-SOCP) framework that maps the continuous search space to a discrete lattice grid, producing initial approximate solutions with grid-restricted translations. A final Fine-Tuning Optimization (FTO) stage then refines these discrete translations into continuous coordinates. To ensure computational tractability over large variable spaces, an efficient geometric preprocessing pipeline prunes symmetric and redundant topological states prior to optimization. Experiments on benchmark Tangram puzzles demonstrate that this approach efficiently yields high-quality approximate solutions, which are subsequently refined into continuous-coordinate configurations that satisfy a strict numerical geometric criterion.
Our method can be generalized to 3D and other 2D tiling problems, with potential applications to DNA computing, to packing structures for advanced manufacturing and to spatial optimization.}


\renewcommand{\thefootnote}{\fnsymbol{footnote}}
\footnotetext[1]{Presented at ODS 2026, the International Conference on
Optimization and Decision Science (Galzignano Terme, Italy, 7--10 September
2026), currently under review for the Springer AIRO Series proceedings. This
is an extended version of the manuscript.}
\renewcommand{\thefootnote}{\arabic{footnote}}
\setcounter{footnote}{0}

\section{Introduction}
\label{sec:intro}
A finite 2D Tangram problem involves covering a target geometry using a given set of polygonal tiles without overlap, utilizing translation, rotation, and reflection. Although intuitively approachable for humans, automated solution methods must navigate a combinatorial explosion within high-dimensional configuration spaces. We introduce a mixed-integer optimization framework to mathematically model and solve these spatial configurations, validating our approach on classical benchmark Tangram puzzles \cite{DH72,Gar74,Ofl93}. The source code and experimental results are made publicly available at \cite{TangramSolverRepo}.

\smallskip\noindent\textbf{Key Contributions.} We position our framework against existing paradigms across two axes: (1)~\textbf{Search Heuristics vs. Mixed-Integer Optimization:} Unlike meta-heuristics, e.g., Simulated Annealing (SA) and Genetic Algorithms (GA), that explore continuous spaces without exploiting strict geometric constraints, often suffering from poor convergence to global minima, our approach converges to precise solutions with a high success rate. (2)~\textbf{Learning-Based vs. Mathematical Programming:} In contrast to data-intensive deep learning approaches that require heavy computational overhead for training, our MI-SOCP paradigm is training-free. By utilizing a one-time offline geometric preprocessing phase, it transforms the layout domain into a highly tractable optimization model. Empirically, our method is effective in solving standard Tangram benchmarks and is naturally extensible to heterogeneous polygons, imperfect covers, and higher-dimensional packing.

\section{Related Work}
\label{sec:related_work}
Finite 2D tiling and packing are well-studied via combinatorial search and mathematical programming.

\smallskip\noindent\textbf{Combinatorial and Heuristic Search:} Tiling  is a challenging problem, many packing variants are NP-complete \cite{Kar72,Dem07,fowler1981}, and tiling simply connected regions with rectangles involves intricate constraints \cite{TilingComplexity-Pak&Yang-2013}. Grid-based puzzles (e.g., polyominoes \cite{tiling_survey}) are often framed as exact cover problems solved via Knuth's Algorithm X \cite{DancingLinks-DonKnuth-2000}. However, continuous puzzles like Tangrams typically require heuristic or meta-heuristic search methods \cite{Dem07}.

\smallskip\noindent\textbf{Modern Computational Approaches:} Recent developments leverage raster-based mathematical morphology for spatial constraints \cite{8919956} or generative AI models \cite{GenerativeTangrams-Yamada-2024,Yam25}. Additionally, Tangram puzzles serve as key benchmarks for evaluating machine spatial reasoning and visual task learning \cite{zhao2022learning,Ji22}.

\smallskip\noindent\textbf{Mathematical Optimization:} In operations research, 2D tiling intersects with irregular strip packing or nesting \cite{WHS07improved,bennell2008geometry}. Mixed-Integer Programming (MIP) is standard for orthogonal bin packing, but extending it to arbitrary polygons with rotational freedom introduces non-convex overlap constraints that are computationally expensive \cite{fasano2014mixed}. Our approach differs by using a spatial discretization pipeline to recast the problem as a highly structured MI-SOCP model.

\section{Problem Formulation}
\begin{figure*}[!ht]
\centering
\begin{tikzpicture}[
    scale=0.98, transform shape,
    inputBlock/.style={draw, rectangle, rounded corners=3pt, text width=2.7cm, minimum height=0.75cm, align=center, fill=gray!5, font=\scriptsize, line width=0.4pt},
    processBlock/.style={draw, rectangle, rounded corners=4pt, text width=6.0cm, minimum height=0.9cm, align=center, fill=blue!2, font=\scriptsize, line width=0.5pt},
    constBlock/.style={draw, rectangle, text width=6.0cm, minimum height=0.8cm, align=left, fill=white, font=\scriptsize, line width=0.5pt, inner sep=4pt},
    fineTuneBlock/.style={draw, rectangle, text width=2.2cm, minimum height=1.2cm, align=center, fill=white, font=\scriptsize, line width=0.5pt},
    arrow/.style={-{Stealth[scale=0.8]}, line width=0.4pt}
]
    \node[inputBlock] (gridInput) at (0, 0) {Angle \& Grid Resolutions:\\ $q_0$, $\Delta s$};
    \node[inputBlock] (tilesInput) at (3.3, 0) {Tiles $\{P_n\}$,\\ $n = 1, \dots, N$};
    \node[inputBlock] (targetInput) at (6.6, 0) {Target Silhouette:\\ $\Omega_G$};

    \node[inputBlock] (genGrid) at (0, -1.2) {Generate Grid};
    \node[processBlock] (validOrient) at (4.9, -1.2) {\textbf{Find all feasible tile placements:}\\ \rule{0pt}{1mm}\tiny$\bullet$ Transformed polygons must be inside $\Omega_G$};

    \node[processBlock] (discretization) at (4.9, -2.5) {\textbf{Discretization:}\\ Sutherland-Hodgman (SH) Algorithm};

    \node[constBlock] (constraints) at (4.9, -3.8) {\textbf{Constraints:} \\ \tiny (1) Linear, (2) SOC,  (3) Integer, (4) Non-Overlap (optional)};

    \node[constBlock, align=center] (optimization) at (4.9, -5.0) {\textbf{Constrained MI-SOCP Optimization:} \\ (Gurobi Solver)};

    \node[fineTuneBlock] (fineTune) at (-0.3, -4.8) {\textbf{Translation Fine Tuning Optimizer (FTO)}};

    \coordinate (outputEnd) at (-0.3, -5.8);

    \draw[arrow] (gridInput.south) -- (genGrid.north);
    
    \draw[arrow] (genGrid.east) -- (validOrient.west);

    \draw[arrow] (genGrid.south) |- (discretization.west) 
        node[left, pos=0.25, font=\tiny, xshift=-2pt] {grid $\mathcal{G}_{\Delta s}$};

    \draw[arrow] (tilesInput.south) -- (tilesInput.south |- validOrient.north);
    \draw[arrow] (targetInput.south) -- (targetInput.south |- validOrient.north);
     
    \draw[arrow] (validOrient.south) -- (discretization.north) 
        node[right, midway, font=\tiny, xshift=2pt] {Valid configs: $P(n, f, \theta, t_{xy})$};

    \draw[arrow] ([xshift=-1.3cm]discretization.south) -- ([xshift=-1.3cm]constraints.north)
        node[left, midway, font=\tiny, xshift=-2pt] {Target $\mathbf{g}$};
    \draw[arrow] ([xshift=1.3cm]discretization.south) -- ([xshift=1.3cm]constraints.north)
        node[right, midway, font=\tiny, xshift=2pt] {Dictionary $\mathcal{D}$};
         
    \draw[arrow] (constraints.south) -- (optimization.north);
    
    \draw[arrow] (optimization.west) -- (optimization.west -| fineTune.east) 
        node[below, midway, font=\tiny, yshift=-1pt] {Solution $\mathbf{\hat{g}}$};
        
    \draw[arrow] (fineTune.south) -- (outputEnd) 
        node[below, font=\tiny] {Final Solution: $\mathbf{g}^*$};

\end{tikzpicture}
\caption{Overview of the MI-SOCP pipeline (lattice mapping, optimization, and FTO). The FTO \textit{exclusively optimizes translations} to compensate for the discrete grid, keeping flips and rotations fixed.}
\label{fig:block_diagram}
\end{figure*}
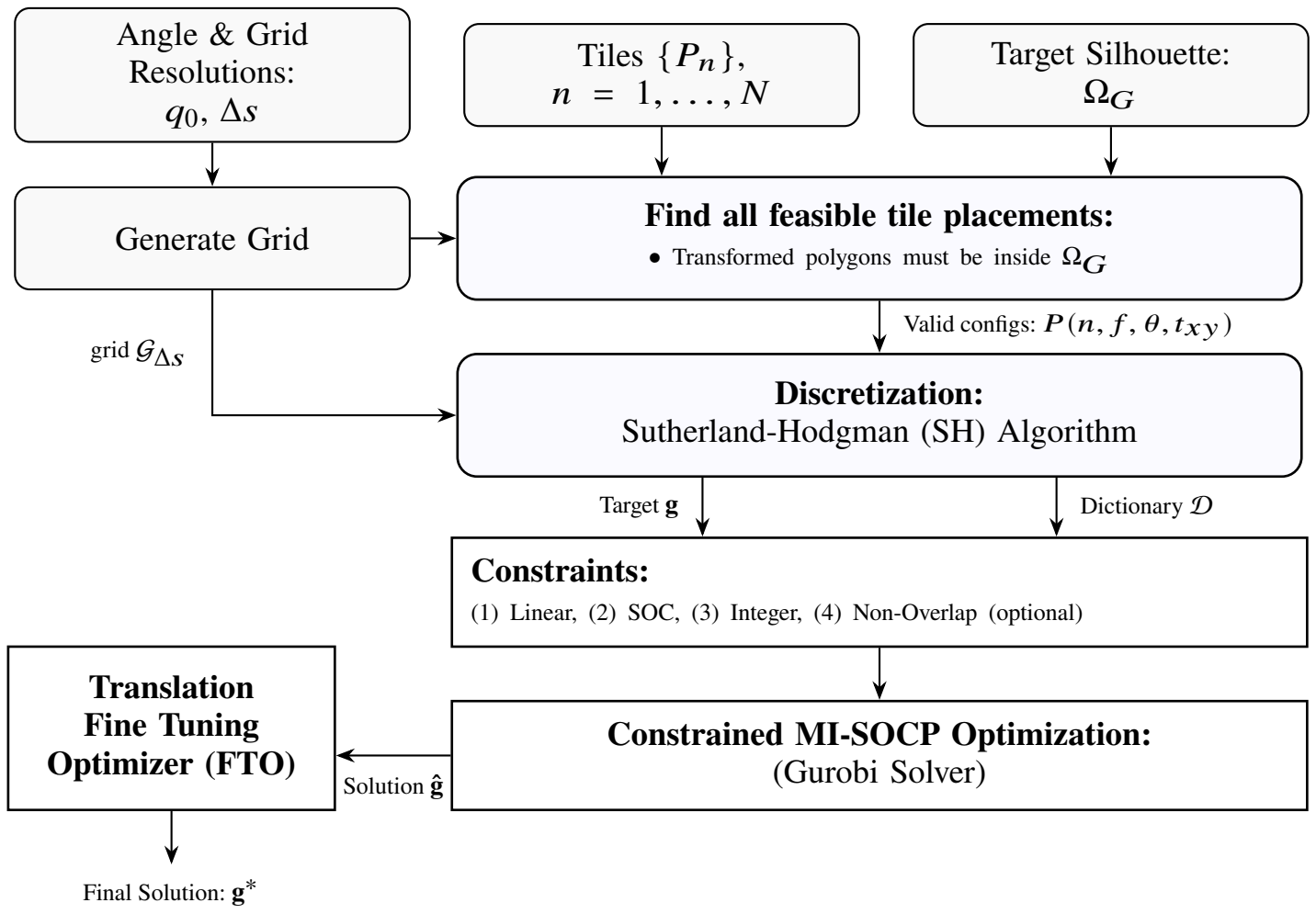

While the Tangram problem is inherently defined over a continuous geometric space, our framework maps this domain onto a discrete lattice grid to enable mathematical programming. This transforms the layout task into a constrained mixed-integer optimization model that seeks the optimal reflection, rotation, and discrete translation for each tile. A final Fine-Tuning Optimization (FTO) stage then refines these grid-aligned translations into continuous coordinates. An overview of this integrated pipeline is illustrated in Figure~\ref{fig:block_diagram}.

\vspace{\baselineskip} 

\subsection{Continuous Mathematical Formulation}
Let $\Omega_{G} \subset \mathbb{R}^2$ be a compact target silhouette geometry (represented by a list of outer ring vertices plus a list of vertices per hole), and $\mathcal{M} = \{1, \dots, N\}$ be the index set of $N$ polygonal tiles. Each tile $n \in \mathcal{M}$ is defined as a closed, compact polygon $P_n \subset \mathbb{R}^2$ initialized at its canonical origin ($\theta = 0^\circ, f = 0, \mathbf{t}_{xy} = [0,0]^\top$). We establish a
bounding box $\mathcal{H} = \{ (x,y) \in \mathbb{R}^2 \mid x_{\ell} \leq x \leq x_{r}, \, y_{b} \leq y \leq y_{t} \}$ chosen such that $\Omega_{G} \subset \mathcal{H}$ (with appropriate padding margins). A rigid transformation operator $\mathcal{T}_n$ maps each tile $n$ to a placement $\tilde{P}_n \subset \mathcal{H}$ using a continuous translation $\mathbf{t}_{xy} \in \mathbb{R}^2$, rotation $\theta \in [0, 2\pi)$, and binary reflection indicator $f \in \{0, 1\}$:
\begin{equation}
\tilde{P}_n = \mathcal{T}_n(P_n; \mathbf{t}_{xy}, \theta, f) = \{ \mathbf{M}(\theta, f)\mathbf{x} + \mathbf{t}_{xy} \mid \mathbf{x} \in P_n \},
\end{equation}
where $\mathbf{M}(\theta, f) = \mathbf{R}(\theta)\mathbf{F}(f)$. The explicit individual component transformations are given by:
\begin{equation}
\mathbf{R}(\theta) = \begin{bmatrix} \cos\theta & -\sin\theta \\ \sin\theta & \cos\theta \end{bmatrix}, \quad \mathbf{F}(f) = \begin{bmatrix} (-1)^f & 0 \\ 0 & 1 \end{bmatrix}, \quad \mathbf{t}_{xy} = \begin{bmatrix} t_x \\ t_y \end{bmatrix}.
\end{equation}

\begin{figure*}[t]
\centering
\tikzset{
    axis/.style={-Stealth, gray, thin}, 
    tile/.style={draw, ultra thick, fill=gray!10, line join=round}, 
    lbl/.style={font=\tiny, inner sep=1pt}
}
\makebox[\textwidth][l]{%
\begin{tabular}{ccc}
    \begin{tikzpicture}[scale=1.4]
        \draw[axis] (-0.1,0) -- (1.1,0) node[right] {$x$};
        \draw[axis] (0,-0.1) -- (0,0.6) node[above] {$y$};
        \draw[tile] (0,0) -- (1,0) -- (0.5,0.5) -- cycle;
        \node[lbl, below left] at (0,0) {$(0,0)$};
        \node[lbl, below] at (1,0) {$(1,0)$}; 
        \node[lbl, above] at (0.5,0.5) {$(1/2,1/2)$};
        \node[font=\tiny, blue, align=center, below] at (0.5,-0.1) {Large Triangle (Qty: 2)};
    \end{tikzpicture} & 
    \begin{tikzpicture}[scale=1.4]
        \draw[axis] (-0.1,0) -- (1.1,0) node[right] {$x$};
        \draw[axis] (0,-0.1) -- (0,0.6) node[above] {$y$};
        \draw[tile] (0,0) -- (0.5,0) -- (0.75,0.25) -- (0.25,0.25) -- cycle;
        \node[lbl, below left] at (0,0) {$(0,0)$}; 
        \node[lbl, below] at (0.5,0) {$(1/2,0)$}; 
        \node[lbl, above] at (0.25,0.25) {$(1/4,1/4)$};
        \node[font=\tiny, blue, align=center, below] at (0.4,-0.1) {Parallelogram (Qty: 1)};
    \end{tikzpicture} &
    \begin{tikzpicture}[scale=1.4]
        \draw[axis] (-0.1,0) -- (1.1,0) node[right] {$x$};
        \draw[axis] (0,-0.1) -- (0,0.6) node[above] {$y$};
        \draw[tile] (0,0) -- (0.5,0) -- (0.25,0.25) -- cycle;
        \node[lbl, below left] at (0,0) {$(0,0)$};
        \node[lbl, below] at (0.5,0) {$(1/2,0)$}; 
        \node[lbl, above] at (0.25,0.25) {$(1/4,1/4)$};
        \node[font=\tiny, blue, align=center, below] at (0.25,-0.1) {Small Triangle (Qty: 2)};
    \end{tikzpicture} \\ [1.0ex]
    \begin{tikzpicture}[scale=1.4]
        \pgfmathsetmacro{\s}{1/sqrt(8)}
        \draw[axis] (-0.1,0) -- (1.1,0) node[right] {$x$};
        \draw[axis] (0,-0.1) -- (0,0.6) node[above] {$y$};
        \draw[tile] (0,0) rectangle (\s,\s);
        \node[lbl, below left] at (0,0) {$(0,0)$};
        \node[lbl, above right] at (\s,\s) {$(\frac{1}{\sqrt{8}},\frac{1}{\sqrt{8}})$};
        \node[font=\tiny, blue, align=center, below] at (0.2,-0.1) {Square (Qty: 1)};
    \end{tikzpicture} & 
    \begin{tikzpicture}[scale=1.4]
        \pgfmathsetmacro{\s}{1/sqrt(8)}
        \pgfmathsetmacro{\twos}{2*\s}
        \draw[axis] (-0.1,0) -- (1.1,0) node[right] {$x$};
        \draw[axis] (0,-0.1) -- (0,0.6) node[above] {$y$};
        \draw[tile] (0,0) -- (\twos,0) -- (\s,\s) -- cycle;
        \node[lbl, below left] at (0,0) {$(0,0)$};
        \node[lbl, below] at (\twos,0) {$(\frac{2}{\sqrt{8}},0)$};
        \node[lbl, above] at (\s,\s) {$(\frac{1}{\sqrt{8}},\frac{1}{\sqrt{8}})$};
        \node[font=\tiny, blue, align=center, below] at (0.35,-0.3) {Medium Triangle (Qty: 1)};
    \end{tikzpicture} & \\
\end{tabular}%
}
\caption{Coordinate systems and geometric specifications for the standard Tangram tile set.}
\label{fig:tangram_coordinates}
\end{figure*}
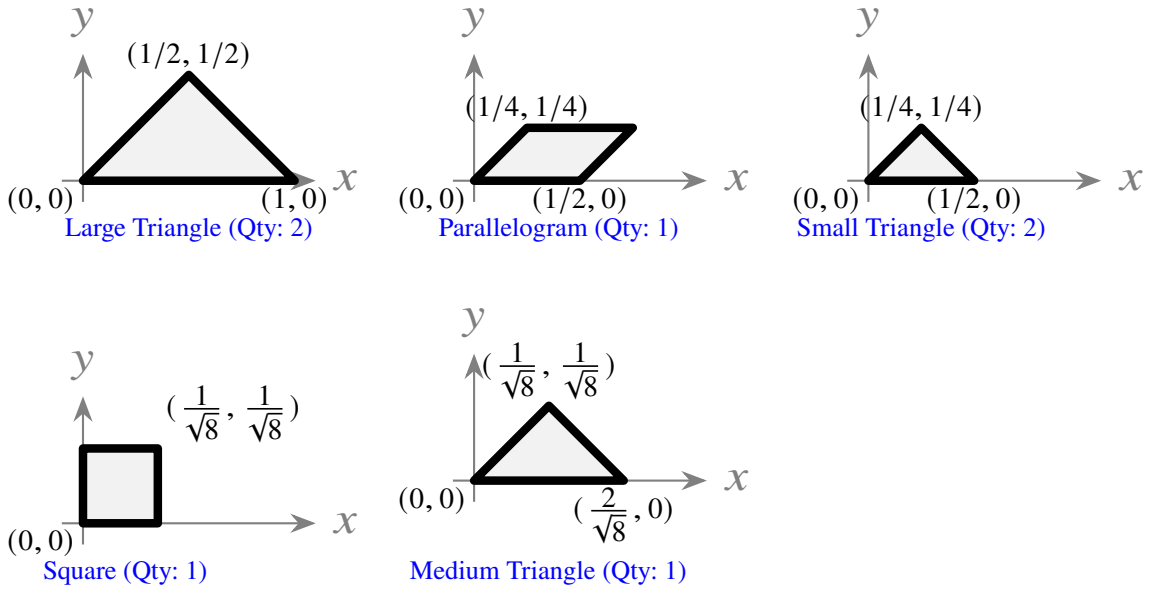

\begin{figure}[htbp]
    \centering
    \includegraphics[width=0.75\linewidth, keepaspectratio]{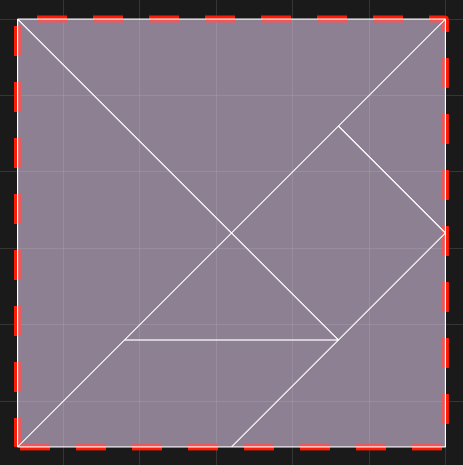}
    \caption{Decomposition example (a Square Tangram).}
    \label{fig:tangram_square_1}
\end{figure}

An exact continuous solution requires finding transformations $\{\mathcal{T}_n\}_{n=1}^N$ satisfying: 
(1)~\textbf{Perfect Coverage:} $\bigcup_{n=1}^N \tilde{P}_n = \Omega_{G}$, and (2)~\textbf{Non-Overlap Condition:} \footnote{\scriptsize 
Explicit pairwise non-overlap constraints,  while supported by our mathematical and solver model (See Section~\ref{sec:non_overlap} for details), are not included in the reported MI-SOCP experiments. Instead, overlap of the final continuous configurations is evaluated directly after FTO using the overlap (OLA) metric defined in Section~\ref{subsec:comparative_benchmark}.}
$\text{int}(\tilde{P}_n) \cap \text{int}(\tilde{P}_m) = \emptyset, \; \forall n, m \in \mathcal{M}, \; n \neq m$, where $\text{int}(\cdot)$ denotes the polygon interior operator. Geometric vertex definitions for the Tangram set are detailed in Figure~\ref{fig:tangram_coordinates}, and a decomposition example for a square target is shown in Figure~\ref{fig:tangram_square_1}.

\vspace{0.1cm} 

\vspace{0.1cm} 
\begin{figure}[htbp]
    \centering
    \includegraphics[width=0.75\linewidth, keepaspectratio]{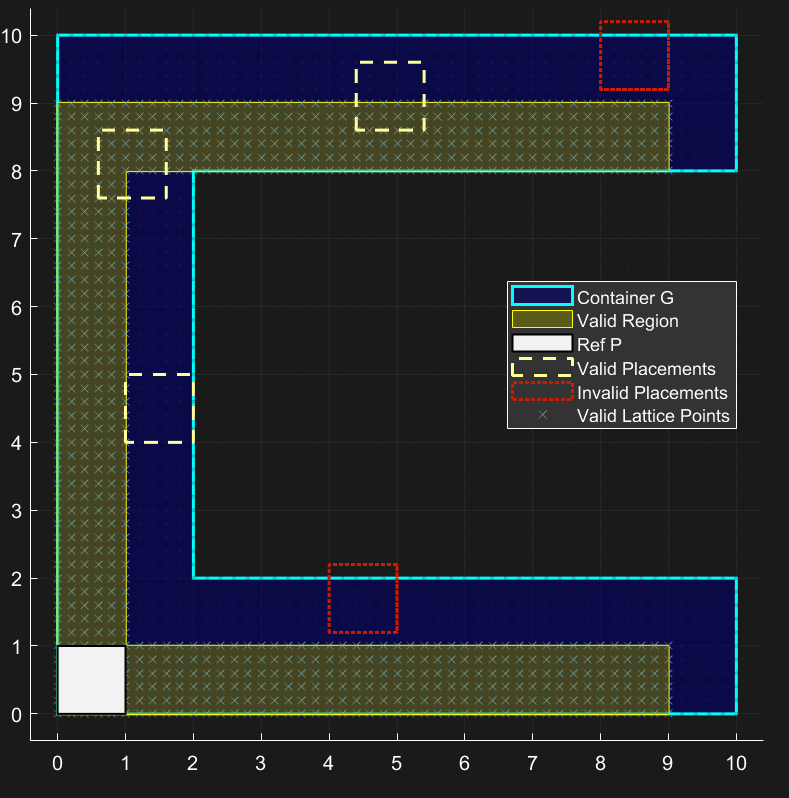}
    \caption{Minkowski subset example.}
    \label{fig:feas_translations_PIP_example_2}
\end{figure}

\vspace{0.1cm} 
\begin{figure}[htbp]
    \centering
    \includegraphics[width=0.75\linewidth, keepaspectratio]{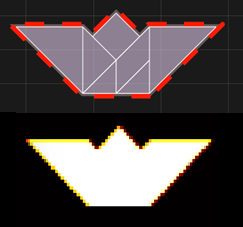}
    \caption{Lattice mapping example (using Sutherland-Hodgman (SH) clipping).}
    \label{fig:tangram_lattice_mapping_1}
\end{figure}

\nopagebreak

\subsection{Space Discretization}
We project $\mathcal{H}$ onto a lattice grid $\mathcal{G}_{\Delta s}$ with step size $\Delta s$. We define grid dimensions $H = \left\lceil \frac{y_{t} - y_{b}}{\Delta s} \right\rceil$, $W = \left\lceil \frac{x_{r} - x_{\ell}}{\Delta s} \right\rceil$, and total number of lattice cells $d = H \cdot W$. Transformations are restricted as follows: translations $\mathbf{t}_{xy}$ are constrained to grid nodes, rotations $\theta \in \{k \cdot 45^\circ\}$, and reflections $f \in \{0,1\}$. Sutherland-Hodgman (SH) clipping \cite{SH74} computes the fractional occupancy $\mathbf{v}_n \in [0, 1]^d$ per configuration, ensuring a finite search space that is mapped to binary selection variables. An example of this lattice mapping procedure is shown in Figure~\ref{fig:tangram_lattice_mapping_1}.

\subsection{Dictionary of Feasible Placements}
A static dictionary $\mathcal{D}$ is precomputed by admitting any transformed state $\tilde{P}_n$ fully contained within the target domain. For Tangrams, feasible translation boundaries $T_{\text{feas}}$ are derived via the Minkowski difference (Figure~\ref{fig:feas_translations_PIP_example_2}):
\begin{equation}
T_{\text{feas}} = \bigcap_{v_i \in \mathcal{T}_n(P_n; \mathbf{0}, \theta, f)} (\Omega^{\text{ch}}_{G} - v_i),
\end{equation}
where $v_i$ denotes the vertices of the transformed tile and $\Omega^{\text{ch}}_{G}$ is the target shape's convex hull. This relaxation prevents the erroneous exclusion of valid translations caused by target concavities or internal holes. False positives introduced by the convex hull relaxation are subsequently filtered out via exact area-inclusion checks. This dictionary generation process is formally detailed in Algorithm~\ref{alg:dict_gen}.

\subsection{Symmetry and Discretization Pipeline}
Redundant states are pruned: most pieces are flip-agnostic ($f=0$), and the square is restricted to $\theta \in \{0^\circ, 45^\circ\}$. Configurations $\tilde{P}_n$ are clipped against $\mathcal{G}_{\Delta s}$ via SH. 2D spatial grids are flattened into 1D vectors of size $d = H \cdot W$ via the vectorization operator $\operatorname{vec}(\cdot)$, yielding profiles $\mathbf{g} = \operatorname{vec}\big(\operatorname{SH}(\Omega_{G}, \mathcal{G}_{\Delta s})\big)$ and $\mathbf{v}_n = \operatorname{vec}\big(\operatorname{SH}(\tilde{P}_n, \mathcal{G}_{\Delta s})\big)$, as detailed in Algorithm~\ref{alg:dict_gen}.

\subsection{Discretization Sensitivity and Resolution Selection}
The step size $\Delta s$ balances geometric precision with optimization complexity. Finer discretization (decreasing $\Delta s$) minimizes quantization error but induces quadratic expansion in the lattice dimension $d = H \cdot W$, inflating dictionary size and runtime. We select a baseline $\Delta s = 1/28$ (relative to a unit square silhouette edge); this resolution ensures high success rates across benchmarks while remaining fully tractable on standard hardware without non-uniform spatial refinement.

\begin{algorithm}[ht]
\linespread{0.8}\selectfont
\DontPrintSemicolon\small
\SetKwInput{Input}{In}
\SetKwInput{Output}{Out}
\Input{$\{P_n\}$, $\Omega_{G}$, $\mathcal{G}_{\Delta s}$, $\Delta s, q_0$}
\Output{Partitioned Dictionary $\mathcal{D} = \{\mathcal{D}_1, \dots, \mathcal{D}_N\}$}
\BlankLine
Init: $\mathcal{D} \gets \emptyset$\;
\For{$n \gets 1$ \KwTo $N$}{
    $\mathcal{D}_n \gets \emptyset$\;
    \For{$f \in \{0, 1\}$, $\theta \in \{k \cdot q_0\}$}{
        $P_{n}' \gets \mathcal{T}_n(P_n; \mathbf{0}, \theta, f)$\;
        \For{$\mathbf{t}_{xy} \in \text{CalcFeasible}(P_{n}', \Omega_{G})$}{
            $\mathcal{D}_n \gets \mathcal{D}_n \cup \{\text{vec}(\text{SH}(\text{translate}(P_{n}', \mathbf{t}_{xy}), \mathcal{G}_{\Delta s}))\}$\;
        }
    }
    $\mathcal{D} \gets \mathcal{D} \cup \{\mathcal{D}_n\}$\;
}
\caption{Dictionary Generation.} 
\label{alg:dict_gen}
\end{algorithm}
\noindent Algorithm~\ref{alg:dict_gen} constructs partitioned subsets $\mathcal{D}_n$, enabling uniqueness constraints in the MI-SOCP model.

\subsection{Fine-Tuning Optimizer (FTO)} 
\label{subsec:fto}
Recall that our MI-SOCP optimizer provides solutions with grid-aligned translations.
We therefore integrate a final pipeline stage that employs a Fine-Tuning Optimizer (FTO) to refine grid-aligned 
solutions (specifically translations) into continuous (and potentially close to exact) coordinates. 
Applied uniformly across all solver outputs as a post-processing step, the FTO freezes discrete flips and rotations 
while optimizing translations to compensate for discretization artifacts, serving as a unified refinement mechanism 
with consistent metrics (see definitions of CA, UCA, OLA, and OSA in Section~\ref{subsec:comparative_benchmark}). 
A successful FTO refinement validates the quality of the underlying grid-aligned solver solution. 
The FTO operates in two sequential stages:

\smallskip\noindent\textbf{Vertex Matching (Stage 1):} Aligns tiles to the target's outer ring vertices. 
For tile $P_n$, let $(x_g, y_g)$ denote the closest vertex in target $G$ to vertex $(x_p, y_p)$ of $P_n$, 
yielding the difference vector $\mathbf{w}_{gp} = (x_g - x_p, y_g - y_p)$. 
If $\lVert \mathbf{w}_{gp} \rVert < \text{T\_NORM\_TH}$ (set to $\lVert [2, 2]^\top \rVert$), 
the fine-tuned translation for $P_n$ is set to $\mathbf{w}_{gp}$ and $P_n$ is added to \texttt{MatchedTilesSet}.

\smallskip\noindent\textbf{Continuous Translation Refinement Optimizer (Stage 2):} Processes unmatched tiles 
(omitting those in \texttt{MatchedTilesSet}) via MATLAB's \texttt{patternsearch()} routine to minimize overlap, 
uncovered, and outside area penalties.

\smallskip\noindent\textbf{Motivation:} By prioritizing high-probability placements via vertex snapping in Stage 1, 
the search space for continuous refinement in Stage 2 is significantly reduced. Crucially, achieving successful refinement 
with minimal UCA, OLA, and OSA metrics via minor translation adjustments provides robust evidence of high solution quality 
from the underlying solver.

\subsection{Non-Overlap Constraints}
\label{sec:non_overlap}
The benchmarks evaluated in this study focus on puzzles that admit an exact cover. 
Consequently, minimizing the reconstruction error, coupled with the translation Fine-Tuning Optimization (FTO) stage, 
proved sufficient to yield successful placements. However, for target profiles lacking a perfect decomposition, 
strict non-overlap constraints become necessary. 

Our optimization model natively supports this extension. Let $x_{n,j} \in \{0,1\}$ be the binary variable selecting 
configuration $\mathbf{v}_{n,j} \in \mathcal{D}_n$. We define the conflict set 
$\mathcal{F}(n,j) = \{ (m, k) \mid m \neq n, \; \texttt{overlap}(P_{n,j}, P_{m,k}) = \text{TRUE} \}$ 
(where \texttt{overlap} is a boolean function checking for intersecting interiors). 
To strictly forbid overlapping tiles, we can enforce the logical implication:

\begin{equation}
x_{n,j} = 1 \implies \sum_{(m,k) \in \mathcal{F}(n,j)} x_{m,k} \leq 0. \label{eq:explicit_overlap}
\end{equation}

While Equation \eqref{eq:explicit_overlap} provides a general framework for handling geometric conflicts in imperfect covers, 
our baseline and presented results rely solely on the residual error metric coupled with the FTO stage, i.e., non-overlap constraints were disabled in our framework.
Full explicit non-overlap constraints are reserved as a modular extension for future work, and can easily be enabled
through a dedicated configuration flag in our simulation code.

\section{Mathematical Optimization Model}
\label{sec:math_model}
The 2D tiling problem is formulated as a Mixed-Integer Second-Order Cone Programming (MI-SOCP) model that minimizes the spatial residual between the target silhouette vector and the aggregate selected tile configurations. Let the grid dimensions after discretization be $H \times W$, yielding a total number of lattice cells $d = H \cdot W$. The target silhouette vector $\mathbf{g}$ resides in $\mathbb{R}^{d \times 1}$. Let $k_n^o$ denote the number of feasible placements (options) in the sub-dictionary $\mathcal{D}_n$ for the $n$-th tile. The total cardinality of the global dictionary matrix $\mathbf{D} \in \mathbb{R}^{d \times k_o}$ is $k_o = \sum_{n=1}^{N} k_n^o$, constructed by horizontally stacking the sub-dictionaries:
\begin{equation}
    \mathbf{D} = \left[ \mathcal{D}_1 \mid \mathcal{D}_2 \mid \cdots \mid \mathcal{D}_N \right].
\end{equation}

We define a global binary selection vector $\mathbf{x}_s \in \{0,1\}^{k_o \times 1}$, partitioned into sub-vectors $\mathbf{x}_s = [\mathbf{x}_1^\top, \dots, \mathbf{x}_N^\top]^\top$, where each $\mathbf{x}_n \in \{0,1\}^{k^{o}_{n} \times 1}$ is an indicator vector activating a specific configuration for tile $n$. Let $\mathbf{z} \in \mathbb{R}^{d \times 1}$ represent the reconstruction error vector, and let $q \in \mathbb{R}_{\geq 0}$ be a continuous optimization decision variable serving as a slack upper bound for the error norm. The complete MI-SOCP optimization framework is formulated as follows:

\begin{myoptbox}
\begin{empheq}{align}
\min_{\mathbf{x}_s, \mathbf{z}, q} \quad & \lambda \cdot q \nonumber \\
\text{s.t.} \quad & \mathbf{g} = \mathbf{D}\mathbf{x}_s + \mathbf{z} \label{eq:reconstruction} \\
& \|\mathbf{z}\|_2 \leq q \label{eq:socp_cone} \\
& \sum_{j=1}^{k_n^o} x_{n,j} = 1, \quad \forall n \in \{1, \dots, N\} \label{eq:uniqueness} \\
& x_{n,j} = 1 \implies \sum_{(m,k) \in \mathcal{F}(n,j)} x_{m,k} \leq 0 \quad \text{(optional)} \label{eq:non_overlap} \\
& \mathbf{x}_s \in \{0, 1\}^{k_o}, \quad 0 \leq q \leq Q_{\max} \label{eq:integer_vars} \\
& -Z_{\max} \leq z_i \leq Z_{\max}, \quad \forall z_i \in \mathbf{z} \label{eq:z_variables}
\end{empheq}
\end{myoptbox}
\noindent where $(\mathbf{x}_s, \mathbf{z}, q)$ is the joint decision tuple. Constraint \eqref{eq:uniqueness} enforces configuration uniqueness per tile, and
\eqref{eq:non_overlap} (optionally) enforces non-overlapping. 
The parameter $\lambda$ scales the objective, while $Z_{\max}$ and $Q_{\max}$ bound the element-wise error and total error norm, respectively. 
In our benchmarks, we set $\lambda=10^3$, $Z_{\max} = \max\{N,10\} = 10$, and $Q_{\max}=10^4$. 

\subsection{Comparative Benchmark and Performance Analysis} 
\label{subsec:comparative_benchmark}
To rigorously evaluate the proposed MI-SOCP framework, a comparative study was conducted against Genetic Algorithm (GA) and Simulated Annealing (SA) baselines across 50 distinct Tangram instances of varying geometric complexity. All source code and experimental results are publicly available to facilitate reproducibility at \cite{TangramSolverRepo}.

\smallskip\noindent\textbf{Experimental Setup:} 
Experiments were run on an Intel i7-8565U (1.80\,GHz, 16\,GB RAM) using MATLAB R2023b. Solvers were configured as follows:
\begin{itemize}\itemsep=0pt\topsep=2pt
\item \textbf{MI-SOCP (Proposed):} Gurobi v12.0.3 \cite{gurobi} with $\text{MIPFocus}=1$ to prioritize feasible solutions.
\item \textbf{GA Baseline:} MATLAB \texttt{ga()} with scattered crossover and custom group-constrained discrete mutation.
\item \textbf{SA Baseline:} MATLAB \texttt{simulannealbnd()} with exponential cooling and a bounds-adjusting fitness function.
\item \textbf{Translation FTO:} Vertex matching followed by MATLAB \texttt{patternsearch()}, see details in Section~\ref{subsec:fto}. 
\end{itemize}

Simulations were implemented in MATLAB, with performance preprocessing accelerated via C++ MEX routines using Clipper2~\cite{Clipper2Repo}. To evaluate stochastic variance, all 50 puzzles were tested across three random seeds with a strict 30-minute time limit per instance (graphical rendering disabled). Table~\ref{tab:solver_parameters} details the parameters, Table~\ref{tab:solver_summary_detailed_50_puzzles} summarizes the multi-run results, and Table~\ref{tab:solver_comparison_results_multirun} summarizes the overall benchmark evaluations.

\begin{table}[!h]
\centering
\caption{Operational Parameters and Code Tolerances}
\label{tab:solver_parameters}
\scriptsize
\tabcolsep=2.5pt
\renewcommand{\arraystretch}{0.85}
\begin{tabular}{llc|llc}
\toprule
\textbf{Sol.} & \textbf{Parameter} & \textbf{Value} & \textbf{Sol.} & \textbf{Parameter} & \textbf{Value} \\
\midrule
\textbf{MISOCP} & \texttt{MIPFocus} & 1 & \textbf{GA} & \texttt{PopulationSize} & 2,000 \\
& \texttt{ImproveStartGap} & 0.59 & & \texttt{mutation\_prob} & 0.3 \\
& \texttt{Heuristics} & 0.05 & & \texttt{MaxTime} & 1,800\,s\textsuperscript{$\dagger$} \\
& \texttt{IntFeasTol} & $10^{-6}$ & & \texttt{MaxGen}/\texttt{Stall} & $10^9$ \\
& \texttt{FeasTol}/\texttt{OptTol} & $10^{-5}$ & \textbf{SA} & \texttt{InitialTemp} & 800 \\
& \texttt{Presolve}/\texttt{PrePasses} & 1 / 3 & & \texttt{MaxTime} & 1,800\,s\textsuperscript{$\dagger$} \\
& \texttt{MIPGap} & $10^{-4}$\textsuperscript{*} & & & \\
& \texttt{MaxTime} & 1,800\,s\textsuperscript{$\dagger$} & & & \\
\textbf{FTO} & \texttt{MaxFunEvals} & $10^4$ & & & \\
& \texttt{MeshTol} & $10^{-4}$ & & & \\
& \texttt{MaxTime} & 300\,s & & & \\
\bottomrule
\end{tabular}\\[2pt]
\raggedright \scriptsize 
\textsuperscript{*}A default relative MIP optimality gap ($\texttt{MIPGap} = 10^{-4}$) was used for all reported results; however, it is worth noting that relaxing this threshold (e.g., to $0.4$) enables early termination on particularly challenging instances (\texttt{shape35}) without sacrificing successful tiling convergence post-FTO.\\[2pt]
\textsuperscript{$\dagger$}A uniform time limit of 1,800 seconds (30 minutes) was enforced for the core solver across all optimization frameworks, with an additional 300-second limit allocated for the subsequent FTO stage and \texttt{patternsearch()}.
\end{table}

\smallskip\noindent\textbf{Success Criteria:}
Outputs from each optimization method undergo a translation Fine-Tuning Optimization (FTO) stage to yield continuous final configurations. These configurations are evaluated using four key performance indicators (KPIs): (1) \textbf{Covered Area (CA):} the target area covered by the union of placed tiles; (2) \textbf{Uncovered Area (UCA):} the empty target area; (3) \textbf{Overlap Area (OLA):} the cumulative area of pairwise tile intersections; and (4) \textbf{Outside Area (OSA):} the tile area extending beyond the target boundary.

\begin{figure*}[t]
    \centering
    \includegraphics[width=0.9\linewidth, keepaspectratio]{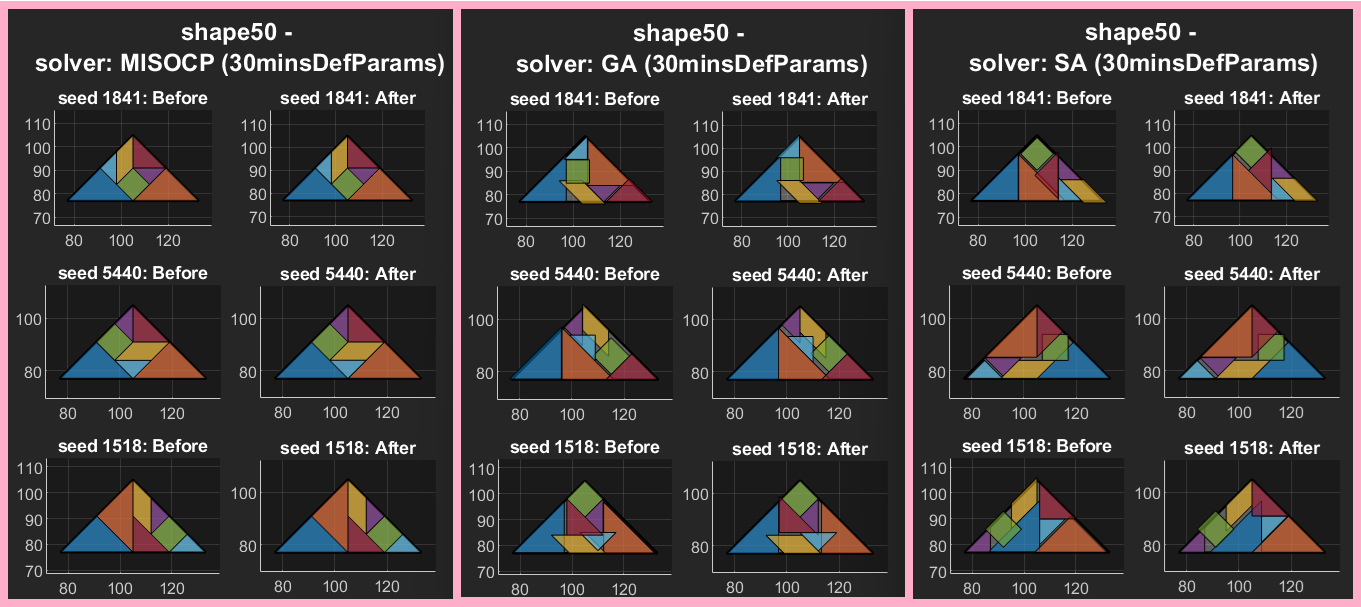}
    \caption{\footnotesize Qualitative impact of the Fine-Tuning Optimization (FTO) stage: initial discrete configurations (left) versus FTO-refined continuous outputs (right). Default parameters and 30 mins budget.}
    \label{fig:FTO_Summary_Puzzle50}
\end{figure*}

An instance is classified as a \textit{Success} if the solver terminates within the 30-minute time limit and the post-FTO solution satisfies:
\begin{equation}
(\text{CA} \geq \text{CA}_{TH}) \;\land\; (\text{UCA} < \text{Tol}_{TH}) \;\land\; (\text{OLA} < \text{Tol}_{TH}) \;\land\; (\text{OSA} < \text{Tol}_{TH}) \label{eq:success_criteria}
\end{equation}
where $\text{CA}_{TH}$ is the required coverage threshold. Given a total tile area of 784, this threshold is set to $\text{CA}_{TH} = 783$, with an error tolerance of $\text{Tol}_{TH} = 10^{-1}$. A demonstrative example of the FTO performance is shown in Figure~\ref{fig:FTO_Summary_Puzzle50}. Note that reported times may marginally exceed the nominal
30-minute limit due to solver termination and logging overhead.\\

\begin{figure*}[ht]
    \centering
    \includegraphics[width=0.8\linewidth, keepaspectratio]{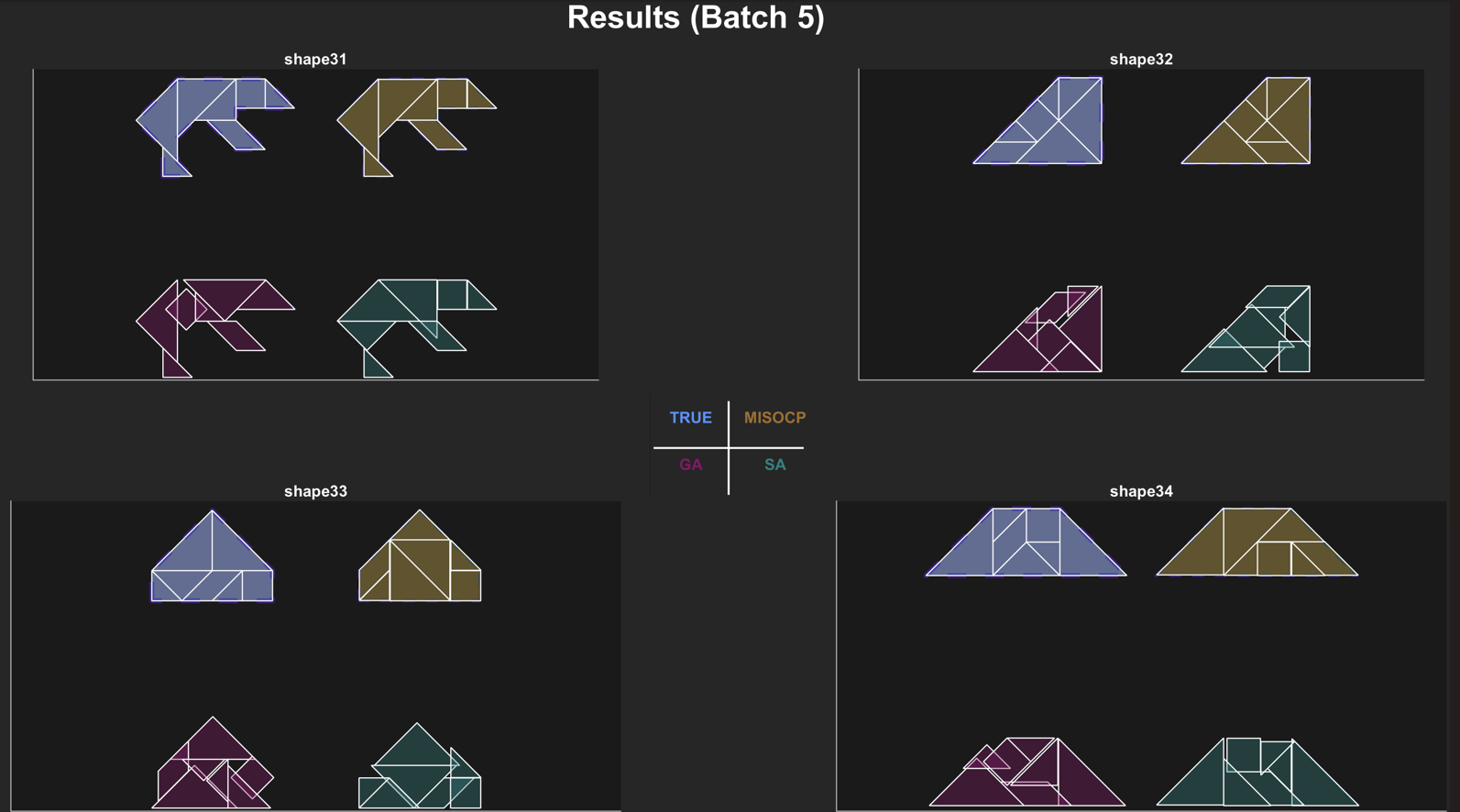}
    \caption{\footnotesize Representative visual examples set 1. Clockwise from top-left: Target Profile (true reference), MI-SOCP result, SA result, and GA result.}
    \label{fig:all_results_1}
\end{figure*}

\begin{figure*}[ht]
    \centering
    \includegraphics[width=0.8\linewidth, keepaspectratio]{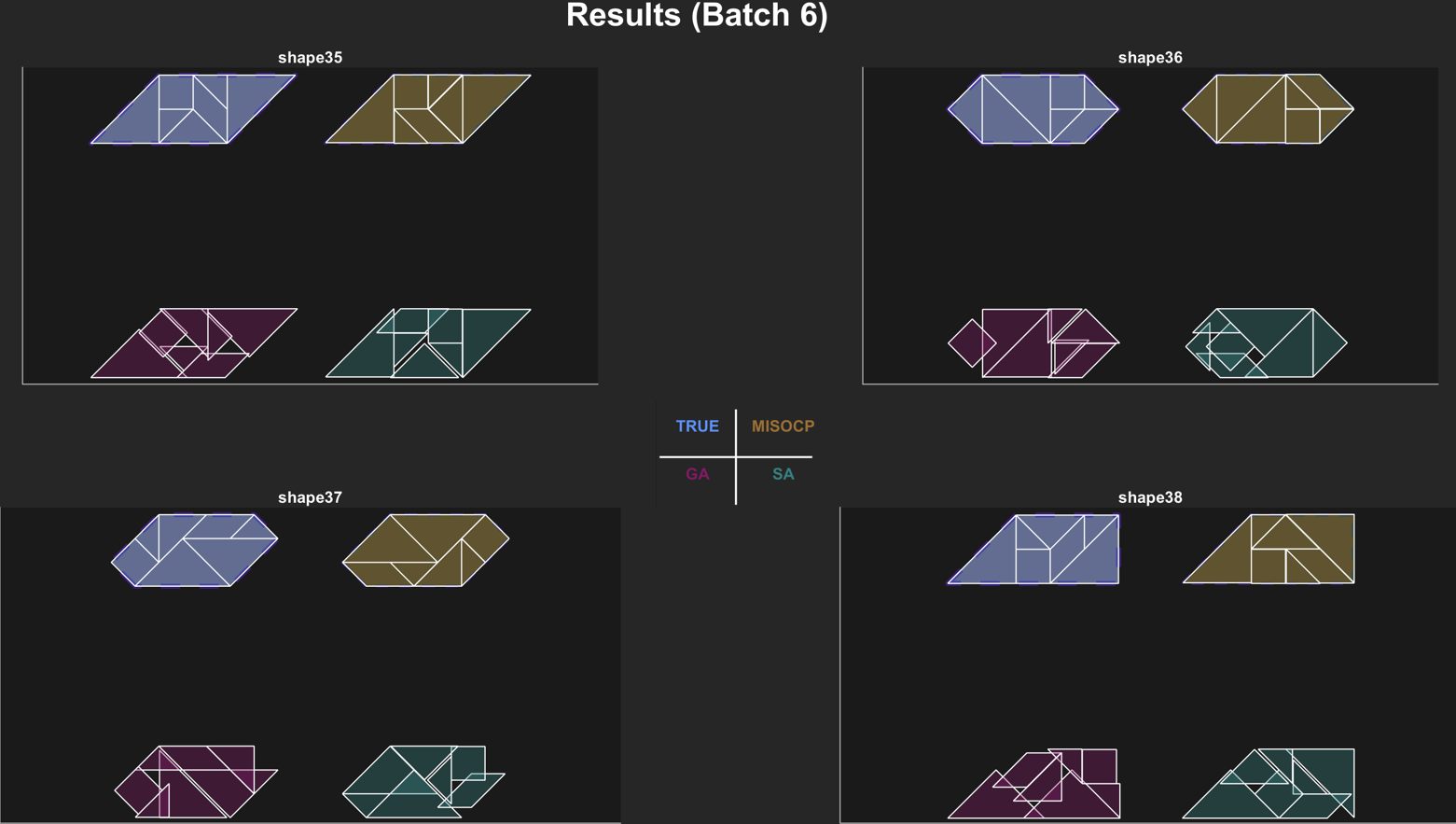}
    \caption{\footnotesize Representative visual examples set 2. Clockwise from top-left: Target Profile (true reference), MI-SOCP result, SA result, and GA result.}
    \label{fig:all_results_2}
\end{figure*}

\smallskip\noindent\textbf{Computational Results:}
Table~\ref{tab:solver_summary_detailed_50_puzzles} details the multi-run performance breakdown across all instances, while Table~\ref{tab:solver_comparison_results_multirun} summarizes the complete 50-instance benchmark. Figures~\ref{fig:all_results_1} and \ref{fig:all_results_2} illustrate results across representative sets, and Figure~\ref{fig:FTO_Summary_Puzzle50} demonstrates FTO performance on a benchmark instance. These results highlight two key insights:
\begin{itemize}\itemsep=0pt\topsep=2pt
    \item \textbf{Success Rate:} MI-SOCP achieved a 98\% success rate (49 of 50 instances fully solved across all three seeds within the given time budget)\footnote{\texttt{shape35} represents the sole timeout instance for MI-SOCP (affecting 2 of the 3 seeds); however, intermediate solutions were robustly rescued and successfully recovered post-FTO, yielding a valid solution (see the \texttt{\_\_RESULTS\_SHAPE\_35} directory in \cite{TangramSolverRepo}).} across all benchmark instances. In contrast, meta-heuristics struggled significantly with combinatorial complexity: GA achieved 0/50 fully successful instances, while SA managed only 3/50 (6\%).
    
    \item \textbf{Runtime Efficiency:} MI-SOCP demonstrated high efficiency, resolving 47 of the 50 instances in under 15 minutes (40 under 5 minutes). Only \texttt{shape35} reached the 30-minute time limit, though its intermediate solution was successfully refined post-FTO. In contrast, GA exceeded the 15-minute threshold across all 50 instances, while SA exceeded this mark on 30 instances.
\end{itemize}

\begin{figure}[!bp]
    \centering
    \setlength{\abovecaptionskip}{2pt}   
    \setlength{\belowcaptionskip}{-6pt}  
    \subfloat[\footnotesize Degenerate optimum.]{\includegraphics[width=0.46\linewidth, height=3.5cm, keepaspectratio]{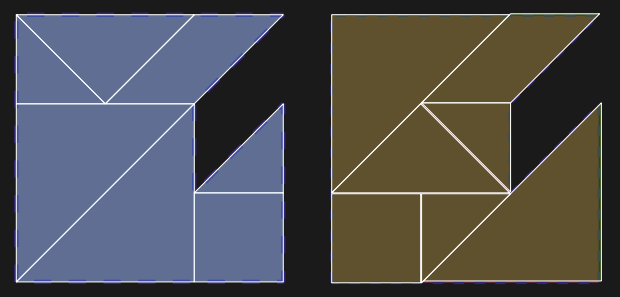}\label{fig:holes_1}}\hspace{1em}%
    \subfloat[\footnotesize Internal void resolution.]{\includegraphics[width=0.46\linewidth, height=3.5cm, keepaspectratio]{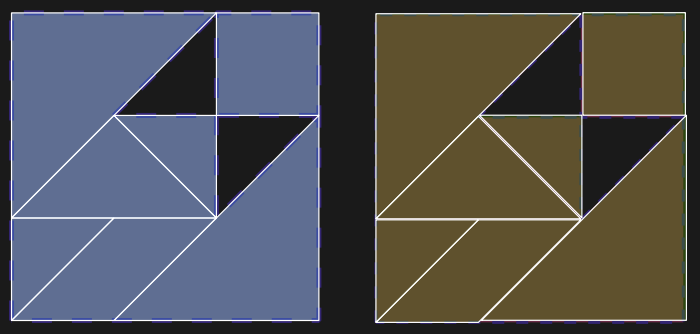}\label{fig:holes_2}}
    \caption{\footnotesize Topological complexity and discretization artifacts. Reference (left); MI-SOCP (right). The model isolates degenerate configurations and cleanly handles internal voids.}
    \label{fig:target_holes_comparison}
\end{figure}

\smallskip\noindent\textbf{MI-SOCP Qualitative Discussion:}
The qualitative performance of the MI-SOCP model is characterized by three primary structural factors:
\begin{enumerate}\itemsep=0pt
    \item \textbf{Alternative Optimal Solutions:} The solver frequently identified degenerate optima, distinct tile arrangements satisfying the target geometry via unique paths, demonstrating multi-modal layout characteristics.
    \item \textbf{Topological Robustness:} As shown in Figure~\ref{fig:target_holes_comparison}, the model resolves targets containing non-simply connected topologies (internal voids) without requiring explicit boundary constraints, validating the fractional coverage approach.
    \item \textbf{Discretization Fidelity:} Global geometric properties remain preserved despite discretization effects. Empirical tests indicate $\Delta s = 1/28$ provides an ideal trade-off between fidelity and computational tractability.
\end{enumerate}

\begin{table*}[ht]
\caption{\footnotesize Detailed solver performance breakdown across 50 instances (3 seeds each).}
\label{tab:solver_summary_detailed_50_puzzles}
\centering
\resizebox{\textwidth}{!}{%
\setlength{\tabcolsep}{4.0pt}
\small
\begin{tabular}{l c c c c c c c c c}
\toprule
\textbf{Solver} & \multicolumn{4}{c}{\textbf{Successful Runs Distribution}} & \multicolumn{5}{c}{\textbf{Average Runtime Distribution (Puzzles)}} \\
\cmidrule(lr){2-5} \cmidrule(lr){6-10}
& \textbf{0 / 3} & \textbf{1 / 3} & \textbf{2 / 3} & \textbf{3 / 3} & \textbf{$< 5$m} & \textbf{5--10m} & \textbf{10--15m} & \textbf{15--30m} & \textbf{$> 30$m} \\
\midrule
SolverGA     & 38 / 50 & 10 / 50 & 2 / 50 & 0 / 50  & 0  & 0 & 0 & 29 & 21 \\
SolverSA     & 44 / 50 & 3 / 50  & 0 / 50 & 3 / 50  & 14 & 4 & 2 & 2  & 28 \\
SolverMISOCP & 0 / 50  & 1 / 50\textsuperscript{*} & 0 / 50 & 49 / 50 & 40 & 4 & 3 & 2  & 1\textsuperscript{**}  \\
\bottomrule
\end{tabular}%
}
\raggedright \scriptsize 
Full results and script outputs are available in \cite{TangramSolverRepo}.\\
\textsuperscript{*}Corresponds to \texttt{shape35}, the sole MI-SOCP timeout instance (affecting 2 of its 3 seeds); however, intermediate solutions resulting from this timeout or a relaxed $\text{MIPGap} = 0.4$ were robustly and successfully refined post-FTO to yield valid tiling solutions (see \texttt{\_\_RESULTS\_SHAPE\_35} in \cite{TangramSolverRepo}).\\
\textsuperscript{**}Corresponds to \texttt{shape35} which timed out in 2 of its 3 seeds.
\end{table*}

\section{Conclusion and Future Work}
\label{sec:conclusion}
This paper presented an MI-SOCP framework that bridges continuous geometric profiles with discrete mathematical optimization using the Sutherland-Hodgman (SH) algorithm. The proposed approach significantly outperformed meta-heuristic baselines, achieving a 98\% success rate across the 50-instance benchmark (reaching 100\% if we count the timed-out \texttt{shape35} success post-FTO). 
Furthermore, the framework efficiently resolved topological complexities, including internal voids and degenerate configurations. The integration of the Fine-Tuning Optimization (FTO) stage and geometric KPIs confirmed that low-residual discrete approximations successfully yield high-quality continuous solutions. Future work will explore adaptive grid refinement schemes to enhance computational efficiency, as well as the application of SAT and SMT solvers for exact solutions to restricted Tangram puzzles. Finally, we plan to extend the framework toward DNA computing, 3D tiling, and packing structures for advanced manufacturing and spatial optimization.

\section*{Acknowledgements}
The work was supported by the Horizon 2020 research and innovation programme for the Bio4Comp project under grant agreement number 732482, and by the Israel Science Foundation (Grant No. 190/19).

\clearpage
\begingroup
  \footnotesize
  \bibliographystyle{spmpsci}
  \bibliography{our_references}
\endgroup

\clearpage
\phantomsection
\section*{Appendix: Additional Numerical Results}
\label{app:numerical_results}

The following table provides the complete multi-run performance metrics for all benchmark instances evaluated across the different solvers. 
All results are provided in \cite{TangramSolverRepo}.

\begin{landscape}
\begingroup
\setlength{\tabcolsep}{1.2pt} 
\scriptsize                   

\begin{longtable}{rlrl *{3}{r r r r r c}}
\caption{\footnotesize Multi-run performance metrics for all benchmark instances.} \label{tab:solver_comparison_results_multirun} \\
\toprule
& & & & \multicolumn{6}{c}{\textbf{SolverGA}} & \multicolumn{6}{c}{\textbf{SolverSA}} & \multicolumn{6}{c}{\textbf{SolverMISOCP}} \\
\cmidrule(lr){5-10} \cmidrule(lr){11-16} \cmidrule(lr){17-22}
ID & Name & Seed & Options & 
Time & CA & UCA & OLA & OSA & Stat &
Time & CA & UCA & OLA & OSA & Stat &
Time & CA & UCA & OLA & OSA & Stat \\
\midrule
\endhead

\bottomrule
\multicolumn{22}{r}{\footnotesize Continued on next page...} \\
\endfoot

\bottomrule
\endlastfoot

1 & camel16 & 1841 & $1.35 \times 10^{20}$ & 27.86 & 767 & 16.80 & 16.80 & 0.00 & [F] & 0.31 & 709 & 74.90 & 50.20 & 24.80 & [F] & 0.11 & 784 & 0.00 & 0.00 & 0.00 & [S] \\
2 & camel16 & 5440 & $1.35 \times 10^{20}$ & 29.77 & 784 & 0.00 & 0.00 & 0.00 & [S] & 0.04 & 727 & 57.40 & 57.40 & 0.00 & [F] & 0.09 & 784 & 0.00 & 0.00 & 0.00 & [S] \\
3 & camel16 & 1518 & $1.35 \times 10^{20}$ & 26.59 & 755 & 29.00 & 26.70 & 2.32 & [F] & 0.08 & 727 & 57.40 & 57.40 & 0.00 & [F] & 0.09 & 784 & 0.00 & 0.00 & 0.00 & [S] \\
4 & shape13 & 1841 & $2.33 \times 10^{18}$ & 21.62 & 750 & 34.40 & 34.40 & 1.43e-04 & [F] & 0.20 & 767 & 16.80 & 16.80 & 0.00 & [F] & 0.45 & 784 & 0.00 & 0.00 & 0.00 & [S] \\
5 & shape13 & 5440 & $2.33 \times 10^{18}$ & 26.77 & 750 & 33.60 & 29.40 & 4.24 & [F] & 0.30 & 726 & 58.10 & 49.70 & 8.41 & [F] & 0.45 & 784 & 0.00 & 0.00 & 0.00 & [S] \\
6 & shape13 & 1518 & $2.33 \times 10^{18}$ & 8.36 & 743 & 41.30 & 41.30 & 5.66e-04 & [F] & 0.11 & 722 & 61.60 & 61.60 & 0.00 & [F] & 0.54 & 784 & 0.00 & 0.00 & 0.00 & [S] \\
7 & shape18 & 1841 & $2.83 \times 10^{18}$ & 29.00 & 757 & 26.70 & 25.20 & 1.45 & [F] & 0.06 & 767 & 16.80 & 16.80 & 0.00 & [F] & 0.64 & 784 & 0.00 & 0.00 & 0.00 & [S] \\
8 & shape18 & 5440 & $2.83 \times 10^{18}$ & 29.16 & 735 & 49.00 & 44.80 & 4.20 & [F] & 0.68 & 784 & 0.00 & 0.00 & 0.00 & [S] & 0.38 & 784 & 0.00 & 0.00 & 0.00 & [S] \\
9 & shape18 & 1518 & $2.83 \times 10^{18}$ & 17.24 & 760 & 23.90 & 22.20 & 1.72 & [F] & 0.26 & 739 & 45.10 & 45.10 & 0.00 & [F] & 0.53 & 784 & 0.00 & 0.00 & 0.00 & [S] \\
10 & shape20 & 1841 & $5.37 \times 10^{19}$ & 26.70 & 759 & 25.20 & 25.20 & 2.40e-03 & [F] & 24.43 & 709 & 75.40 & 52.60 & 22.90 & [F] & 0.98 & 784 & 0.00 & 0.00 & 0.00 & [S] \\
11 & shape20 & 5440 & $5.37 \times 10^{19}$ & 27.39 & 724 & 60.10 & 47.50 & 12.50 & [F] & 27.94 & 727 & 57.40 & 42.90 & 14.50 & [F] & 1.48 & 784 & 0.00 & 0.00 & 0.00 & [S] \\
12 & shape20 & 1518 & $5.37 \times 10^{19}$ & 23.94 & 741 & 43.20 & 23.00 & 20.20 & [F] & 25.07 & 735 & 49.00 & 49.00 & 0.00 & [F] & 1.45 & 784 & 0.00 & 0.00 & 0.00 & [S] \\
13 & shape2 & 1841 & $5.05 \times 10^{19}$ & 26.43 & 776 & 8.41 & 8.41 & 0.00 & [F] & 0.04 & 767 & 16.80 & 16.80 & 0.00 & [F] & 0.80 & 784 & 0.00 & 0.00 & 0.00 & [S] \\
14 & shape2 & 5440 & $5.05 \times 10^{19}$ & 24.67 & 743 & 41.10 & 31.80 & 9.35 & [F] & 24.85 & 776 & 8.41 & 8.41 & 0.00 & [F] & 1.02 & 784 & 0.00 & 0.00 & 0.00 & [S] \\
15 & shape2 & 1518 & $5.05 \times 10^{19}$ & 22.98 & 750 & 33.80 & 22.30 & 11.60 & [F] & 0.26 & 750 & 33.60 & 25.20 & 8.41 & [F] & 1.16 & 784 & 0.00 & 0.00 & 0.00 & [S] \\
16 & shape34 & 1841 & $8.16 \times 10^{20}$ & 18.42 & 748 & 36.30 & 36.30 & 0.00 & [F] & 0.19 & 727 & 56.90 & 56.90 & 0.00 & [F] & 13.13 & 784 & 1.21e-02 & 2.43e-03 & 9.67e-03 & [S] \\
17 & shape34 & 5440 & $8.16 \times 10^{20}$ & 19.08 & 733 & 50.90 & 47.40 & 3.52 & [F] & 0.50 & 738 & 46.30 & 38.70 & 7.66 & [F] & 30.04 & 784 & 3.23e-03 & 2.43e-03 & 8.01e-04 & [S] \\
18 & shape34 & 1518 & $8.16 \times 10^{20}$ & 28.13 & 751 & 33.30 & 29.10 & 4.21 & [F] & 0.21 & 736 & 47.70 & 44.70 & 2.96 & [F] & 30.04 & 784 & 1.21e-02 & 2.43e-03 & 9.67e-03 & [S] \\
19 & shape36 & 1841 & $1.30 \times 10^{21}$ & 25.11 & 764 & 20.20 & 19.20 & 0.93 & [F] & 0.15 & 743 & 41.30 & 41.30 & 0.00 & [F] & 4.03 & 784 & 1.60e-03 & 1.60e-03 & 3.27e-09 & [S] \\
20 & shape36 & 5440 & $1.30 \times 10^{21}$ & 27.68 & 756 & 28.00 & 26.10 & 1.95 & [F] & 0.25 & 749 & 35.20 & 33.90 & 1.30 & [F] & 4.86 & 784 & 1.60e-03 & 1.60e-03 & 3.27e-09 & [S] \\
21 & shape36 & 1518 & $1.30 \times 10^{21}$ & 17.88 & 764 & 19.60 & 18.50 & 1.15 & [F] & 0.07 & 731 & 52.50 & 48.20 & 4.34 & [F] & 5.67 & 784 & 1.60e-03 & 1.60e-03 & 3.27e-09 & [S] \\
22 & shape38 & 1841 & $1.40 \times 10^{21}$ & 22.72 & 762 & 22.30 & 20.90 & 1.40 & [F] & 0.31 & 748 & 35.80 & 35.70 & 0.15 & [F] & 11.50 & 784 & 2.09e-02 & 2.09e-02 & 1.60e-06 & [S] \\
23 & shape38 & 5440 & $1.40 \times 10^{21}$ & 23.17 & 750 & 33.70 & 22.80 & 11.00 & [F] & 0.19 & 758 & 25.50 & 21.50 & 4.00 & [F] & 13.35 & 784 & 1.21e-02 & 1.21e-02 & 3.35e-07 & [S] \\
24 & shape38 & 1518 & $1.40 \times 10^{21}$ & 26.88 & 760 & 23.90 & 23.90 & 0.00 & [F] & 0.33 & 743 & 41.20 & 38.10 & 3.13 & [F] & 14.78 & 784 & 5.60e-03 & 5.60e-03 & 0.00 & [S] \\
25 & shape39 & 1841 & $7.03 \times 10^{20}$ & 20.90 & 769 & 15.30 & 15.30 & 0.00 & [F] & 0.30 & 757 & 26.60 & 3.17 & 23.50 & [F] & 7.48 & 784 & 0.00 & 0.00 & 0.00 & [S] \\
26 & shape39 & 5440 & $7.03 \times 10^{20}$ & 29.36 & 758 & 25.90 & 21.70 & 4.20 & [F] & 0.15 & 755 & 28.50 & 27.20 & 1.36 & [F] & 7.16 & 784 & 0.00 & 0.00 & 0.00 & [S] \\
27 & shape39 & 1518 & $7.03 \times 10^{20}$ & 27.31 & 748 & 36.00 & 26.70 & 9.24 & [F] & 0.46 & 771 & 13.40 & 8.12 & 5.28 & [F] & 7.89 & 784 & 0.00 & 0.00 & 0.00 & [S] \\
28 & shape42 & 1841 & $2.02 \times 10^{21}$ & 18.29 & 728 & 56.10 & 42.40 & 13.80 & [F] & 0.06 & 729 & 54.60 & 50.20 & 4.43 & [F] & 3.88 & 784 & 0.00 & 0.00 & 0.00 & [S] \\
29 & shape42 & 5440 & $2.02 \times 10^{21}$ & 29.57 & 726 & 57.80 & 54.90 & 2.86 & [F] & 0.09 & 727 & 57.40 & 57.40 & 0.00 & [F] & 3.29 & 784 & 0.00 & 0.00 & 0.00 & [S] \\
30 & shape42 & 1518 & $2.02 \times 10^{21}$ & 26.75 & 758 & 26.40 & 26.40 & 0.00 & [F] & 0.43 & 746 & 37.70 & 35.10 & 2.67 & [F] & 3.02 & 784 & 0.00 & 0.00 & 0.00 & [S] \\
31 & shape43 & 1841 & $1.12 \times 10^{21}$ & 29.34 & 759 & 24.50 & 24.50 & 3.02e-08 & [F] & 0.34 & 766 & 18.30 & 16.80 & 1.44 & [F] & 3.03 & 784 & 0.00 & 0.00 & 0.00 & [S] \\
32 & shape43 & 5440 & $1.12 \times 10^{21}$ & 24.29 & 730 & 54.30 & 54.30 & 0.00 & [F] & 0.26 & 721 & 62.50 & 49.20 & 13.30 & [F] & 1.98 & 784 & 0.00 & 0.00 & 0.00 & [S] \\
33 & shape43 & 1518 & $1.12 \times 10^{21}$ & 25.89 & 740 & 43.70 & 21.50 & 22.20 & [F] & 0.08 & 735 & 49.00 & 49.00 & 0.00 & [F] & 3.14 & 784 & 0.00 & 0.00 & 0.00 & [S] \\
34 & shape47 & 1841 & $8.87 \times 10^{21}$ & 25.71 & 743 & 40.60 & 29.50 & 11.10 & [F] & 0.28 & 770 & 13.80 & 7.89 & 5.95 & [F] & 3.82 & 784 & 0.00 & 0.00 & 0.00 & [S] \\
35 & shape47 & 5440 & $8.87 \times 10^{21}$ & 23.18 & 735 & 48.90 & 42.90 & 6.03 & [F] & 0.10 & 734 & 49.70 & 13.50 & 36.10 & [F] & 3.56 & 784 & 0.00 & 0.00 & 0.00 & [S] \\
36 & shape47 & 1518 & $8.87 \times 10^{21}$ & 28.51 & 738 & 45.60 & 33.40 & 12.20 & [F] & 0.80 & 680 & 104.00 & 57.30 & 47.20 & [F] & 3.52 & 784 & 0.00 & 0.00 & 0.00 & [S] \\
37 & shape51 & 1841 & $2.92 \times 10^{21}$ & 26.59 & 735 & 49.00 & 49.00 & 0.00 & [F] & 0.11 & 718 & 66.30 & 61.80 & 5.34 & [F] & 0.27 & 784 & 0.00 & 0.00 & 0.00 & [S] \\
38 & shape51 & 5440 & $2.92 \times 10^{21}$ & 25.73 & 735 & 48.60 & 48.60 & 0.00 & [F] & 0.49 & 726 & 58.40 & 57.70 & 0.73 & [F] & 0.13 & 784 & 0.00 & 0.00 & 0.00 & [S] \\
39 & shape51 & 1518 & $2.92 \times 10^{21}$ & 23.37 & 767 & 16.80 & 16.80 & 0.00 & [F] & 0.83 & 738 & 46.20 & 45.40 & 0.85 & [F] & 0.15 & 784 & 0.00 & 0.00 & 0.00 & [S] \\
40 & shape52 & 1841 & $2.31 \times 10^{21}$ & 28.78 & 754 & 29.60 & 27.60 & 1.97 & [F] & 0.64 & 748 & 35.70 & 35.60 & 0.08 & [F] & 4.69 & 784 & 4.00e-03 & 4.00e-03 & 0.00 & [S] \\
41 & shape52 & 5440 & $2.31 \times 10^{21}$ & 29.03 & 759 & 25.20 & 23.00 & 2.23 & [F] & 0.93 & 752 & 32.30 & 23.30 & 8.94 & [F] & 6.10 & 784 & 4.00e-03 & 4.00e-03 & 0.00 & [S] \\
42 & shape52 & 1518 & $2.31 \times 10^{21}$ & 26.62 & 757 & 26.90 & 24.10 & 2.81 & [F] & 0.72 & 749 & 35.40 & 35.20 & 0.13 & [F] & 30.06 & 784 & 3.20e-03 & 2.40e-03 & 8.01e-04 & [S] \\
43 & shape54 & 1841 & $1.81 \times 10^{17}$ & 25.25 & 765 & 18.90 & 13.70 & 5.25 & [F] & 29.85 & 784 & 0.00 & 0.00 & 0.00 & [S] & 0.07 & 784 & 0.00 & 0.00 & 0.00 & [S] \\
44 & shape54 & 5440 & $1.81 \times 10^{17}$ & 29.13 & 784 & 0.00 & 0.00 & 0.00 & [S] & 3.05 & 761 & 23.20 & 21.70 & 1.44 & [F] & 0.08 & 784 & 0.00 & 0.00 & 0.00 & [S] \\
45 & shape54 & 1518 & $1.81 \times 10^{17}$ & 28.24 & 767 & 16.80 & 12.60 & 4.20 & [F] & 8.16 & 750 & 33.60 & 29.40 & 4.20 & [F] & 0.06 & 784 & 0.00 & 0.00 & 0.00 & [S] \\
46 & shape55 & 1841 & $9.57 \times 10^{17}$ & 6.96 & 784 & 0.00 & 0.00 & 0.00 & [S] & 20.81 & 784 & 0.00 & 0.00 & 0.00 & [S] & 0.06 & 784 & 0.00 & 0.00 & 0.00 & [S] \\
47 & shape55 & 5440 & $9.57 \times 10^{17}$ & 23.09 & 736 & 47.60 & 46.60 & 1.05 & [F] & 8.02 & 735 & 49.00 & 49.00 & 0.00 & [F] & 0.06 & 784 & 0.00 & 0.00 & 0.00 & [S] \\
48 & shape55 & 1518 & $9.57 \times 10^{17}$ & 28.53 & 776 & 8.41 & 8.41 & 0.00 & [F] & 0.08 & 718 & 65.80 & 65.80 & 0.00 & [F] & 0.06 & 784 & 0.00 & 0.00 & 0.00 & [S] \\
49 & shape56 & 1841 & $6.44 \times 10^{17}$ & 28.16 & 759 & 25.20 & 25.20 & 0.00 & [F] & 14.92 & 784 & 0.00 & 0.00 & 0.00 & [S] & 0.09 & 784 & 0.00 & 0.00 & 0.00 & [S] \\
50 & shape56 & 5440 & $6.44 \times 10^{17}$ & 29.82 & 751 & 33.20 & 25.90 & 7.33 & [F] & 13.61 & 784 & 0.00 & 0.00 & 0.00 & [S] & 0.17 & 784 & 0.00 & 0.00 & 0.00 & [S] \\
51 & shape56 & 1518 & $6.44 \times 10^{17}$ & 27.74 & 742 & 41.60 & 36.10 & 5.45 & [F] & 13.66 & 784 & 0.00 & 0.00 & 0.00 & [S] & 0.18 & 784 & 0.00 & 0.00 & 0.00 & [S] \\
52 & shape58 & 1841 & $6.11 \times 10^{19}$ & 24.38 & 756 & 28.10 & 28.10 & 0.09 & [F] & 0.13 & 731 & 53.00 & 33.30 & 19.60 & [F] & 0.69 & 784 & 5.66e-04 & 5.66e-04 & 0.00 & [S] \\
53 & shape58 & 5440 & $6.11 \times 10^{19}$ & 15.13 & 753 & 31.00 & 31.00 & 0.00 & [F] & 0.09 & 743 & 41.20 & 35.30 & 5.97 & [F] & 0.80 & 784 & 0.00 & 0.00 & 0.00 & [S] \\
54 & shape58 & 1518 & $6.11 \times 10^{19}$ & 28.37 & 768 & 16.40 & 12.80 & 3.60 & [F] & 0.18 & 741 & 42.90 & 42.90 & 3.68e-09 & [F] & 0.97 & 784 & 0.00 & 0.00 & 0.00 & [S] \\
55 & shape59 & 1841 & $5.20 \times 10^{18}$ & 27.58 & 753 & 30.90 & 18.30 & 12.60 & [F] & 16.36 & 748 & 36.50 & 15.70 & 20.80 & [F] & 5.91 & 784 & 0.00 & 0.00 & 0.00 & [S] \\
56 & shape59 & 5440 & $5.20 \times 10^{18}$ & 28.13 & 770 & 14.10 & 14.10 & 0.00 & [F] & 0.45 & 744 & 40.30 & 29.60 & 10.60 & [F] & 4.59 & 784 & 0.00 & 0.00 & 0.00 & [S] \\
57 & shape59 & 1518 & $5.20 \times 10^{18}$ & 29.29 & 770 & 14.10 & 14.10 & 0.00 & [F] & 0.20 & 771 & 12.60 & 8.41 & 4.20 & [F] & 4.52 & 784 & 0.00 & 0.00 & 0.00 & [S] \\
58 & shape61 & 1841 & $9.29 \times 10^{19}$ & 27.09 & 747 & 37.50 & 33.70 & 3.74 & [F] & 0.18 & 730 & 54.00 & 54.00 & 0.00 & [F] & 4.26 & 784 & 2.43e-03 & 2.43e-03 & 0.00 & [S] \\
59 & shape61 & 5440 & $9.29 \times 10^{19}$ & 21.37 & 740 & 43.70 & 43.70 & 5.12e-04 & [F] & 0.10 & 767 & 16.80 & 16.80 & 5.23e-08 & [F] & 4.83 & 784 & 2.43e-03 & 2.43e-03 & 0.00 & [S] \\
60 & shape61 & 1518 & $9.29 \times 10^{19}$ & 18.22 & 760 & 23.90 & 23.90 & 0.00 & [F] & 0.10 & 732 & 52.10 & 20.70 & 31.50 & [F] & 27.16 & 784 & 2.43e-03 & 2.43e-03 & 0.00 & [S] \\
61 & shape10 & 1841 & $1.33 \times 10^{20}$ & 30.00 & 721 & 63.30 & 60.40 & 2.94 & [F] & 30.00 & 703 & 81.40 & 78.80 & 2.52 & [F] & 0.40 & 784 & 0.00 & 0.00 & 0.00 & [S] \\
62 & shape10 & 5440 & $1.33 \times 10^{20}$ & 30.00 & 746 & 37.80 & 37.80 & 0.00 & [F] & 30.00 & 724 & 60.30 & 49.40 & 10.90 & [F] & 0.45 & 784 & 0.00 & 0.00 & 0.00 & [S] \\
63 & shape10 & 1518 & $1.33 \times 10^{20}$ & 30.00 & 750 & 33.60 & 25.20 & 8.41 & [F] & 30.00 & 749 & 35.20 & 5.44 & 29.80 & [F] & 0.42 & 784 & 0.00 & 0.00 & 0.00 & [S] \\
64 & shape17 & 1841 & $1.55 \times 10^{19}$ & 30.00 & 760 & 24.50 & 15.20 & 9.31 & [F] & 30.00 & 710 & 74.20 & 60.90 & 13.30 & [F] & 0.72 & 784 & 0.00 & 0.00 & 0.00 & [S] \\
65 & shape17 & 5440 & $1.55 \times 10^{19}$ & 18.41 & 784 & 0.00 & 0.00 & 0.00 & [S] & 30.00 & 757 & 27.10 & 18.70 & 8.41 & [F] & 0.92 & 784 & 0.00 & 0.00 & 0.00 & [S] \\
66 & shape17 & 1518 & $1.55 \times 10^{19}$ & 30.00 & 748 & 35.60 & 27.10 & 8.41 & [F] & 30.00 & 690 & 94.30 & 76.40 & 17.90 & [F] & 0.83 & 784 & 0.00 & 0.00 & 0.00 & [S] \\
67 & shape19 & 1841 & $8.67 \times 10^{19}$ & 30.00 & 767 & 16.80 & 16.80 & 0.00 & [F] & 30.00 & 737 & 47.00 & 43.00 & 4.00 & [F] & 0.19 & 784 & 0.00 & 0.00 & 0.00 & [S] \\
68 & shape19 & 5440 & $8.67 \times 10^{19}$ & 21.96 & 784 & 0.00 & 0.00 & 0.00 & [S] & 30.00 & 686 & 98.00 & 98.00 & 0.00 & [F] & 0.19 & 784 & 0.00 & 0.00 & 0.00 & [S] \\
69 & shape19 & 1518 & $8.67 \times 10^{19}$ & 30.00 & 767 & 16.80 & 16.80 & 0.00 & [F] & 30.00 & 750 & 33.60 & 33.60 & 0.00 & [F] & 0.19 & 784 & 0.00 & 0.00 & 0.00 & [S] \\
70 & shape21 & 1841 & $2.16 \times 10^{15}$ & 28.67 & 784 & 0.00 & 0.00 & 0.00 & [S] & 26.94 & 784 & 0.00 & 0.00 & 0.00 & [S] & 1.42 & 784 & 0.00 & 0.00 & 0.00 & [S] \\
71 & shape21 & 5440 & $2.16 \times 10^{15}$ & 21.28 & 784 & 0.00 & 0.00 & 0.00 & [S] & 29.23 & 784 & 0.00 & 0.00 & 0.00 & [S] & 1.18 & 784 & 0.00 & 0.00 & 0.00 & [S] \\
72 & shape21 & 1518 & $2.16 \times 10^{15}$ & 30.00 & 757 & 27.20 & 27.20 & 0.00 & [F] & 27.26 & 784 & 0.00 & 0.00 & 0.00 & [S] & 1.49 & 784 & 0.00 & 0.00 & 0.00 & [S] \\
73 & shape22 & 1841 & $5.45 \times 10^{17}$ & 30.00 & 766 & 18.30 & 18.30 & 0.00 & [F] & 30.00 & 759 & 24.60 & 24.60 & 0.00 & [F] & 0.33 & 784 & 0.00 & 0.00 & 0.00 & [S] \\
74 & shape22 & 5440 & $5.45 \times 10^{17}$ & 30.00 & 743 & 41.50 & 41.50 & 0.00 & [F] & 30.00 & 759 & 24.60 & 24.60 & 0.00 & [F] & 0.32 & 784 & 0.00 & 0.00 & 0.00 & [S] \\
75 & shape22 & 1518 & $5.45 \times 10^{17}$ & 30.00 & 759 & 25.20 & 25.20 & 0.00 & [F] & 30.00 & 767 & 16.80 & 16.80 & 0.00 & [F] & 0.38 & 784 & 0.00 & 0.00 & 0.00 & [S] \\
76 & shape23 & 1841 & $3.23 \times 10^{19}$ & 30.00 & 746 & 37.80 & 37.80 & 1.60e-03 & [F] & 30.00 & 753 & 31.30 & 21.90 & 9.41 & [F] & 0.11 & 784 & 0.00 & 0.00 & 0.00 & [S] \\
77 & shape23 & 5440 & $3.23 \times 10^{19}$ & 30.00 & 754 & 30.10 & 17.50 & 12.60 & [F] & 30.00 & 742 & 41.80 & 33.40 & 8.41 & [F] & 0.10 & 784 & 0.00 & 0.00 & 0.00 & [S] \\
78 & shape23 & 1518 & $3.23 \times 10^{19}$ & 30.00 & 754 & 30.10 & 9.13 & 21.00 & [F] & 30.00 & 756 & 28.10 & 25.20 & 2.88 & [F] & 0.11 & 784 & 0.00 & 0.00 & 0.00 & [S] \\
79 & shape24 & 1841 & $9.35 \times 10^{18}$ & 30.00 & 753 & 30.80 & 15.40 & 15.40 & [F] & 30.00 & 726 & 58.30 & 55.60 & 2.78 & [F] & 0.21 & 784 & 0.00 & 0.00 & 0.00 & [S] \\
80 & shape24 & 5440 & $9.35 \times 10^{18}$ & 30.00 & 734 & 50.40 & 50.40 & 0.00 & [F] & 30.00 & 735 & 49.00 & 49.00 & 0.00 & [F] & 0.49 & 784 & 0.00 & 0.00 & 0.00 & [S] \\
81 & shape24 & 1518 & $9.35 \times 10^{18}$ & 30.00 & 737 & 46.90 & 29.70 & 17.30 & [F] & 30.00 & 730 & 53.80 & 50.10 & 3.70 & [F] & 0.24 & 784 & 0.00 & 0.00 & 0.00 & [S] \\
82 & shape25 & 1841 & $1.21 \times 10^{19}$ & 30.00 & 767 & 16.80 & 16.80 & 0.00 & [F] & 30.00 & 763 & 21.00 & 21.00 & 0.00 & [F] & 0.39 & 784 & 0.00 & 0.00 & 0.00 & [S] \\
83 & shape25 & 5440 & $1.21 \times 10^{19}$ & 30.00 & 728 & 56.00 & 53.80 & 2.16 & [F] & 30.00 & 718 & 65.80 & 65.80 & 0.00 & [F] & 0.48 & 784 & 0.00 & 0.00 & 0.00 & [S] \\
84 & shape25 & 1518 & $1.21 \times 10^{19}$ & 30.00 & 759 & 25.20 & 25.20 & 0.00 & [F] & 30.00 & 767 & 16.80 & 16.80 & 0.00 & [F] & 0.52 & 784 & 0.00 & 0.00 & 0.00 & [S] \\
85 & shape26 & 1841 & $1.95 \times 10^{19}$ & 17.81 & 784 & 0.00 & 0.00 & 0.00 & [S] & 30.00 & 767 & 16.80 & 16.80 & 0.00 & [F] & 1.77 & 784 & 0.00 & 0.00 & 0.00 & [S] \\
86 & shape26 & 5440 & $1.95 \times 10^{19}$ & 30.00 & 754 & 30.00 & 25.10 & 4.92 & [F] & 30.00 & 748 & 35.70 & 34.20 & 1.45 & [F] & 5.77 & 784 & 0.00 & 0.00 & 0.00 & [S] \\
87 & shape26 & 1518 & $1.95 \times 10^{19}$ & 30.00 & 767 & 16.80 & 16.80 & 0.00 & [F] & 30.00 & 750 & 33.60 & 33.60 & 0.00 & [F] & 3.87 & 784 & 0.00 & 0.00 & 0.00 & [S] \\
88 & shape29 & 1841 & $3.38 \times 10^{19}$ & 30.00 & 734 & 49.70 & 49.70 & 0.00 & [F] & 30.00 & 735 & 49.00 & 49.00 & 0.00 & [F] & 0.11 & 784 & 0.00 & 0.00 & 0.00 & [S] \\
89 & shape29 & 5440 & $3.38 \times 10^{19}$ & 30.00 & 756 & 27.80 & 27.80 & 0.00 & [F] & 30.00 & 767 & 16.80 & 16.80 & 0.00 & [F] & 0.13 & 784 & 0.00 & 0.00 & 0.00 & [S] \\
90 & shape29 & 1518 & $3.38 \times 10^{19}$ & 30.00 & 753 & 30.90 & 30.90 & 0.00 & [F] & 30.00 & 767 & 17.40 & 17.40 & 0.00 & [F] & 0.24 & 784 & 0.00 & 0.00 & 0.00 & [S] \\
91 & shape30 & 1841 & $1.36 \times 10^{18}$ & 9.13 & 784 & 0.00 & 0.00 & 0.00 & [S] & 20.16 & 784 & 0.00 & 0.00 & 0.00 & [S] & 0.69 & 784 & 0.00 & 0.00 & 0.00 & [S] \\
92 & shape30 & 5440 & $1.36 \times 10^{18}$ & 22.26 & 784 & 0.00 & 0.00 & 0.00 & [S] & 0.09 & 784 & 0.00 & 0.00 & 0.00 & [S] & 0.44 & 784 & 0.00 & 0.00 & 0.00 & [S] \\
93 & shape30 & 1518 & $1.36 \times 10^{18}$ & 30.00 & 776 & 8.41 & 8.41 & 0.00 & [F] & 5.37 & 784 & 0.00 & 0.00 & 0.00 & [S] & 0.35 & 784 & 0.00 & 0.00 & 0.00 & [S] \\
94 & shape31 & 1841 & $9.56 \times 10^{18}$ & 30.00 & 751 & 32.70 & 10.90 & 21.80 & [F] & 30.00 & 767 & 16.80 & 16.80 & 0.00 & [F] & 0.77 & 784 & 0.00 & 0.00 & 0.00 & [S] \\
95 & shape31 & 5440 & $9.56 \times 10^{18}$ & 30.00 & 750 & 33.60 & 33.60 & 0.00 & [F] & 30.00 & 699 & 85.00 & 76.70 & 8.35 & [F] & 0.20 & 784 & 0.00 & 0.00 & 0.00 & [S] \\
96 & shape31 & 1518 & $9.56 \times 10^{18}$ & 30.00 & 759 & 24.50 & 16.10 & 8.41 & [F] & 30.00 & 724 & 60.00 & 37.70 & 22.20 & [F] & 0.64 & 784 & 0.00 & 0.00 & 0.00 & [S] \\
97 & shape32 & 1841 & $2.28 \times 10^{21}$ & 30.00 & 738 & 46.20 & 46.20 & 0.00 & [F] & 30.00 & 742 & 42.30 & 40.80 & 1.44 & [F] & 0.12 & 784 & 0.00 & 0.00 & 0.00 & [S] \\
98 & shape32 & 5440 & $2.28 \times 10^{21}$ & 30.00 & 737 & 46.80 & 41.00 & 5.81 & [F] & 30.00 & 736 & 47.90 & 45.00 & 2.94 & [F] & 0.45 & 784 & 0.00 & 0.00 & 0.00 & [S] \\
99 & shape32 & 1518 & $2.28 \times 10^{21}$ & 30.00 & 753 & 31.10 & 31.10 & 0.00 & [F] & 30.00 & 766 & 18.30 & 18.30 & 0.00 & [F] & 0.38 & 784 & 0.00 & 0.00 & 0.00 & [S] \\
100 & shape33 & 1841 & $2.18 \times 10^{21}$ & 30.00 & 750 & 33.60 & 33.60 & 0.00 & [F] & 30.00 & 726 & 58.10 & 37.60 & 20.50 & [F] & 30.04 & 784 & 6.47e-03 & 6.46e-03 & 7.17e-08 & [S] \\
101 & shape33 & 5440 & $2.18 \times 10^{21}$ & 30.00 & 733 & 50.50 & 50.50 & 0.00 & [F] & 30.00 & 762 & 22.50 & 22.50 & 0.00 & [F] & 21.06 & 784 & 6.47e-03 & 6.46e-03 & 7.17e-08 & [S] \\
102 & shape33 & 1518 & $2.18 \times 10^{21}$ & 30.00 & 764 & 19.80 & 19.80 & 4.00e-03 & [F] & 30.00 & 746 & 38.20 & 38.20 & 0.00 & [F] & 6.33 & 784 & 6.47e-03 & 6.46e-03 & 7.17e-08 & [S] \\
103 & shape35\textsuperscript{*} & 1841 & $1.11 \times 10^{21}$ & 27.05 & 755 & 29.00 & 28.20 & 0.799 & [F] & 0.37 & 761 & 23.30 & 20.30 & 2.95 & [F] & 30.05 & 784 & 4.03e-03 & 4.03e-03 & 0.00 & [F*] \\
104 & shape35\textsuperscript{*} & 5440 & $1.11 \times 10^{21}$ & 29.32 & 744 & 40.10 & 37.60 & 2.51 & [F] & 0.04 & 767 & 16.80 & 0.795 & 16.00 & [F] & 30.03 & 784 & 4.83e-03 & 4.03e-03 & 8.01e-04 & [F*] \\
105 & shape35 & 1518 & $1.11 \times 10^{21}$ & 21.21 & 751 & 33.20 & 32.10 & 1.08 & [F] & 0.69 & 742 & 42.50 & 41.50 & 1.02 & [F] & 25.24 & 784 & 4.80e-03 & 4.80e-03 & 0.00 & [S] \\
\addlinespace[3pt]
\multicolumn{22}{l}{\footnotesize \textsuperscript{*}Denotes a 30-minute solver timeout with early return; nevertheless, the intermediate solution was successfully refined by FTO.} \\
\addlinespace[3pt]
106 & shape37 & 1841 & $1.49 \times 10^{21}$ & 30.00 & 754 & 30.10 & 29.40 & 0.72 & [F] & 30.00 & 758 & 26.00 & 26.00 & 0.00 & [F] & 0.13 & 784 & 0.00 & 0.00 & 0.00 & [S] \\
107 & shape37 & 5440 & $1.49 \times 10^{21}$ & 30.00 & 737 & 47.10 & 44.90 & 2.16 & [F] & 30.00 & 770 & 14.10 & 4.20 & 9.85 & [F] & 0.20 & 784 & 0.00 & 0.00 & 0.00 & [S] \\
108 & shape37 & 1518 & $1.49 \times 10^{21}$ & 30.00 & 767 & 16.80 & 16.80 & 0.00 & [F] & 30.00 & 733 & 51.40 & 47.40 & 4.00 & [F] & 0.17 & 784 & 0.00 & 0.00 & 0.00 & [S] \\
109 & shape40 & 1841 & $4.21 \times 10^{19}$ & 30.00 & 769 & 15.40 & 15.40 & 0.00 & [F] & 30.00 & 735 & 49.00 & 49.00 & 0.00 & [F] & 2.32 & 784 & 0.00 & 0.00 & 0.00 & [S] \\
110 & shape40 & 5440 & $4.21 \times 10^{19}$ & 28.75 & 784 & 0.00 & 0.00 & 0.00 & [S] & 30.00 & 743 & 40.60 & 32.20 & 8.41 & [F] & 2.18 & 784 & 0.00 & 0.00 & 0.00 & [S] \\
111 & shape40 & 1518 & $4.21 \times 10^{19}$ & 30.00 & 756 & 28.30 & 26.90 & 1.45 & [F] & 30.00 & 718 & 65.80 & 65.10 & 0.73 & [F] & 3.34 & 784 & 0.00 & 0.00 & 0.00 & [S] \\
112 & shape41 & 1841 & $8.62 \times 10^{21}$ & 30.00 & 745 & 39.20 & 35.00 & 4.20 & [F] & 30.00 & 726 & 57.70 & 7.29 & 50.40 & [F] & 4.93 & 784 & 0.00 & 0.00 & 0.00 & [S] \\
113 & shape41 & 5440 & $8.62 \times 10^{21}$ & 30.00 & 708 & 75.80 & 32.40 & 43.40 & [F] & 30.00 & 715 & 68.70 & 30.20 & 38.50 & [F] & 6.04 & 784 & 0.00 & 0.00 & 0.00 & [S] \\
114 & shape41 & 1518 & $8.62 \times 10^{21}$ & 30.00 & 713 & 71.10 & 35.80 & 35.30 & [F] & 30.00 & 726 & 57.90 & 53.70 & 4.20 & [F] & 13.22 & 784 & 0.00 & 0.00 & 0.00 & [S] \\
115 & shape44 & 1841 & $1.68 \times 10^{19}$ & 30.00 & 741 & 43.40 & 39.20 & 4.20 & [F] & 30.00 & 734 & 50.00 & 42.20 & 7.80 & [F] & 0.42 & 784 & 0.00 & 0.00 & 0.00 & [S] \\
116 & shape44 & 5440 & $1.68 \times 10^{19}$ & 30.00 & 734 & 50.40 & 25.20 & 25.20 & [F] & 30.00 & 743 & 40.60 & 32.20 & 8.41 & [F] & 0.33 & 784 & 0.00 & 0.00 & 0.00 & [S] \\
117 & shape44 & 1518 & $1.68 \times 10^{19}$ & 30.00 & 776 & 8.41 & 8.41 & 0.00 & [F] & 30.00 & 750 & 33.60 & 16.80 & 16.80 & [F] & 0.31 & 784 & 0.00 & 0.00 & 0.00 & [S] \\
118 & shape45 & 1841 & $5.49 \times 10^{20}$ & 30.00 & 765 & 18.90 & 17.60 & 1.33 & [F] & 30.00 & 751 & 33.40 & 33.40 & 2.94e-08 & [F] & 2.97 & 784 & 0.00 & 0.00 & 0.00 & [S] \\
119 & shape45 & 5440 & $5.49 \times 10^{20}$ & 30.00 & 740 & 43.60 & 42.30 & 1.36 & [F] & 30.00 & 741 & 43.40 & 42.00 & 1.36 & [F] & 2.39 & 784 & 0.00 & 0.00 & 0.00 & [S] \\
120 & shape45 & 1518 & $5.49 \times 10^{20}$ & 30.00 & 755 & 29.40 & 12.80 & 16.60 & [F] & 30.00 & 767 & 16.80 & 16.80 & 8.01e-04 & [F] & 0.87 & 784 & 0.00 & 0.00 & 0.00 & [S] \\
121 & shape46 & 1841 & $1.41 \times 10^{20}$ & 30.00 & 762 & 22.50 & 22.50 & 0.00 & [F] & 30.00 & 719 & 65.30 & 54.40 & 10.90 & [F] & 1.55 & 784 & 0.00 & 0.00 & 0.00 & [S] \\
122 & shape46 & 5440 & $1.41 \times 10^{20}$ & 30.00 & 748 & 36.50 & 32.70 & 3.70 & [F] & 30.00 & 735 & 48.80 & 39.70 & 10.10 & [F] & 3.40 & 784 & 0.00 & 0.00 & 0.00 & [S] \\
123 & shape46 & 1518 & $1.41 \times 10^{20}$ & 24.15 & 784 & 0.00 & 0.00 & 0.00 & [S] & 30.00 & 712 & 72.20 & 65.80 & 6.37 & [F] & 3.77 & 784 & 0.00 & 0.00 & 0.00 & [S] \\
124 & shape48 & 1841 & $4.72 \times 10^{21}$ & 30.00 & 758 & 25.80 & 25.80 & 1.09e-03 & [F] & 30.00 & 735 & 49.00 & 49.00 & 0.00 & [F] & 4.28 & 784 & 0.00 & 0.00 & 0.00 & [S] \\
125 & shape48 & 5440 & $4.72 \times 10^{21}$ & 30.00 & 730 & 53.70 & 53.60 & 7.60e-02 & [F] & 30.00 & 720 & 64.40 & 64.40 & 0.00 & [F] & 4.81 & 784 & 8.01e-04 & 8.01e-04 & 3.27e-09 & [S] \\
126 & shape48 & 1518 & $4.72 \times 10^{21}$ & 30.00 & 734 & 50.20 & 45.40 & 4.86 & [F] & 30.00 & 747 & 37.10 & 37.10 & 0.00 & [F] & 3.93 & 784 & 0.00 & 0.00 & 0.00 & [S] \\
127 & shape49 & 1841 & $1.95 \times 10^{21}$ & 30.00 & 738 & 45.90 & 34.60 & 11.30 & [F] & 30.00 & 735 & 49.00 & 49.00 & 0.00 & [F] & 4.21 & 784 & 1.60e-03 & 1.60e-03 & 3.27e-09 & [S] \\
128 & shape49 & 5440 & $1.95 \times 10^{21}$ & 30.00 & 742 & 42.20 & 41.70 & 0.50 & [F] & 30.00 & 753 & 30.90 & 29.40 & 1.44 & [F] & 3.55 & 784 & 1.60e-03 & 1.60e-03 & 3.27e-09 & [S] \\
129 & shape49 & 1518 & $1.95 \times 10^{21}$ & 30.00 & 745 & 38.60 & 26.30 & 12.20 & [F] & 30.00 & 743 & 41.30 & 41.30 & 0.00 & [F] & 4.23 & 784 & 1.60e-03 & 1.60e-03 & 3.27e-09 & [S] \\
130 & shape50 & 1841 & $1.37 \times 10^{21}$ & 30.00 & 746 & 38.40 & 21.90 & 16.50 & [F] & 30.00 & 754 & 29.90 & 28.50 & 1.44 & [F] & 0.51 & 784 & 0.00 & 0.00 & 0.00 & [S] \\
131 & shape50 & 5440 & $1.37 \times 10^{21}$ & 30.00 & 757 & 26.60 & 26.60 & 0.00 & [F] & 30.00 & 752 & 31.90 & 30.90 & 1.00 & [F] & 0.57 & 784 & 0.00 & 0.00 & 0.00 & [S] \\
132 & shape50 & 1518 & $1.37 \times 10^{21}$ & 30.00 & 754 & 29.80 & 28.80 & 1.00 & [F] & 30.00 & 755 & 28.80 & 28.80 & 0.00 & [F] & 0.17 & 784 & 0.00 & 0.00 & 0.00 & [S] \\
133 & shape53 & 1841 & $2.16 \times 10^{19}$ & 30.00 & 735 & 49.00 & 49.00 & 0.00 & [F] & 30.00 & 745 & 39.10 & 32.90 & 6.25 & [F] & 0.11 & 784 & 0.00 & 0.00 & 0.00 & [S] \\
134 & shape53 & 5440 & $2.16 \times 10^{19}$ & 30.00 & 767 & 16.80 & 16.80 & 0.00 & [F] & 30.00 & 750 & 33.60 & 32.90 & 0.73 & [F] & 0.08 & 784 & 0.00 & 0.00 & 0.00 & [S] \\
135 & shape53 & 1518 & $2.16 \times 10^{19}$ & 30.00 & 745 & 39.20 & 24.00 & 15.20 & [F] & 30.00 & 767 & 16.80 & 16.80 & 0.00 & [F] & 0.08 & 784 & 0.00 & 0.00 & 0.00 & [S] \\
136 & shape57 & 1841 & $2.84 \times 10^{20}$ & 30.00 & 748 & 35.60 & 35.40 & 0.16 & [F] & 30.00 & 736 & 47.50 & 39.10 & 8.38 & [F] & 7.05 & 784 & 0.00 & 0.00 & 0.00 & [S] \\
137 & shape57 & 5440 & $2.84 \times 10^{20}$ & 21.73 & 784 & 0.00 & 0.00 & 0.00 & [S] & 30.00 & 742 & 41.70 & 40.10 & 1.60 & [F] & 8.83 & 784 & 0.00 & 0.00 & 0.00 & [S] \\
138 & shape57 & 1518 & $2.84 \times 10^{20}$ & 30.00 & 746 & 37.60 & 33.60 & 4.00 & [F] & 30.00 & 725 & 58.80 & 50.40 & 8.41 & [F] & 5.51 & 784 & 0.00 & 0.00 & 0.00 & [S] \\
139 & shape60 & 1841 & $1.67 \times 10^{22}$ & 30.00 & 710 & 74.40 & 56.90 & 17.50 & [F] & 30.00 & 713 & 71.40 & 53.20 & 18.20 & [F] & 2.50 & 784 & 0.00 & 0.00 & 0.00 & [S] \\
140 & shape60 & 5440 & $1.67 \times 10^{22}$ & 30.00 & 752 & 32.20 & 22.90 & 9.32 & [F] & 30.00 & 759 & 25.00 & 25.00 & 0.00 & [F] & 3.89 & 784 & 0.00 & 0.00 & 0.00 & [S] \\
141 & shape60 & 1518 & $1.67 \times 10^{22}$ & 30.00 & 735 & 49.00 & 44.10 & 4.89 & [F] & 30.00 & 709 & 75.10 & 22.00 & 53.10 & [F] & 1.72 & 784 & 0.00 & 0.00 & 0.00 & [S] \\
142 & shape62 & 1841 & $2.05 \times 10^{18}$ & 30.00 & 750 & 33.60 & 33.60 & 0.00 & [F] & 30.00 & 772 & 11.60 & 10.70 & 0.98 & [F] & 0.93 & 784 & 0.00 & 0.00 & 0.00 & [S] \\
143 & shape62 & 5440 & $2.05 \times 10^{18}$ & 30.00 & 759 & 25.20 & 21.00 & 4.20 & [F] & 30.00 & 752 & 32.20 & 24.50 & 7.69 & [F] & 0.78 & 784 & 0.00 & 0.00 & 0.00 & [S] \\
144 & shape62 & 1518 & $2.05 \times 10^{18}$ & 22.19 & 784 & 0.00 & 0.00 & 0.00 & [S] & 30.00 & 767 & 16.80 & 12.60 & 4.20 & [F] & 1.26 & 784 & 0.00 & 0.00 & 0.00 & [S] \\
145 & shape8 & 1841 & $3.86 \times 10^{21}$ & 30.00 & 733 & 50.80 & 46.40 & 4.45 & [F] & 30.00 & 718 & 66.40 & 46.30 & 20.00 & [F] & 1.15 & 784 & 0.00 & 0.00 & 0.00 & [S] \\
146 & shape8 & 5440 & $3.86 \times 10^{21}$ & 30.00 & 748 & 35.60 & 30.30 & 5.30 & [F] & 30.00 & 719 & 64.50 & 29.00 & 35.50 & [F] & 1.01 & 784 & 0.00 & 0.00 & 0.00 & [S] \\
147 & shape8 & 1518 & $3.86 \times 10^{21}$ & 30.00 & 739 & 44.70 & 43.30 & 1.36 & [F] & 30.00 & 731 & 52.60 & 52.60 & 0.00 & [F] & 1.26 & 784 & 0.00 & 0.00 & 0.00 & [S] \\
148 & square1 & 1841 & $6.05 \times 10^{21}$ & 30.00 & 746 & 38.20 & 33.60 & 4.66 & [F] & 30.00 & 759 & 24.50 & 20.60 & 3.95 & [F] & 0.08 & 784 & 0.00 & 0.00 & 0.00 & [S] \\
149 & square1 & 5440 & $6.05 \times 10^{21}$ & 30.00 & 768 & 16.20 & 16.20 & 0.09 & [F] & 30.00 & 745 & 39.10 & 34.70 & 4.39 & [F] & 0.18 & 784 & 0.00 & 0.00 & 0.00 & [S] \\
150 & square1 & 1518 & $6.05 \times 10^{21}$ & 30.00 & 753 & 31.20 & 31.20 & 0.00 & [F] & 30.00 & 741 & 43.40 & 41.70 & 1.70 & [F] & 0.23 & 784 & 0.00 & 0.00 & 0.00 & [S] \\

\bottomrule
\end{longtable}
\endgroup
\end{landscape}

\end{document}